\documentclass[letterpaper, 10 pt, journal, twoside]{IEEEtran}
\usepackage{amsmath,amsfonts}
\usepackage{algorithmic}
\usepackage{array}
\usepackage[caption=false,font=footnotesize]{subfig}
\usepackage{textcomp}
\usepackage{stfloats}
\usepackage{url}
\usepackage{verbatim}
\usepackage{graphicx}
\usepackage{balance}
\usepackage[bookmarks=false]{hyperref}
\hypersetup{hidelinks,
	linkcolor=green,  
	anchorcolor=black,
	citecolor=red,  
	filecolor=black,  
	menucolor=black,  
	urlcolor=blue,
	pdftitle={PF-MPPI: A Sampling-Based Framework for Obstacle-Aware Target-Tracking in Cluttered Environments},
	pdfauthor={Marcelo Jacinto, Jo{\~a}o B. Pinto, Ravi Regalo and Rita Cunha},
	pdfsubject={},	
	pdfkeywords={Aerial Systems: Perception and Autonomy, Motion Control, Collision Avoidance, Target Tracking},
	pdfstartview=FitV,
	pdfdisplaydoctitle=true,
	breaklinks=true
}

\usepackage{amsmath,amssymb,amsfonts}
\usepackage{mathtools}
\usepackage{float}
\usepackage{siunitx}
\usepackage{cite}
\usepackage{algorithmic}
\usepackage{algorithm}
\usepackage[table,xcdraw]{xcolor}
\usepackage{tikz}

\newcommand{\vect}[1]{\mathbf{#1}}
\newcommand{\vectg}[1]{\boldsymbol{#1}}

\newtheorem{remark}{Remark}

\newcommand{\circledroman}[1]{%
	\tikz[baseline=-0.7ex]{%
		\node[draw,circle,inner sep=0.5pt,minimum size=1.1em,font=\scriptsize, text height=1.3ex,text depth=0pt]
		(char) {\strut #1};%
	}%
}
\usepackage{booktabs, multirow}

\begin{document}
\title{PF-MPPI: A Sampling-Based Framework for Obstacle-Aware Target-Tracking in Cluttered Environments}
\author{Marcelo Jacinto, Jo{\~a}o B. Pinto, Ravi Regalo and Rita Cunha
\thanks{The work of M. Jacinto and J. B. Pinto was supported by the PhD Grants from Funda\c{c}{\~a}o para a Ci{\^e}ncia e a Tecnologia
(FCT) [DOI: \href{https://doi.org/10.54499/2022.09587.BD}{10.54499/2022.09587.BD} and~\href{https://doi.org/10.54499/2022.12145.BD}{10.54499/2022.12145.BD}]. This work was also supported by FCT, Portugal through LARSyS [DOI: \href{https://doi.org/10.54499/LA/P/0083/2020}{10.54499/LA/P/0083/2020} and \href{https://doi.org/10.54499/UID/50009/2025}{10.54499/UID/50009/2025}]}
\thanks{The authors are with the Institute for Systems and Robotics, Laboratory of Robotics and Engineering Systems, Instituto Superior Técnico, University of Lisbon, Portugal. E-mails: {\{marcelo.jacinto, joao.s.pinto, ravi.regalo, rita.cunha\}@tecnico.ulisboa.pt}} %
}

\markboth{Preprint version. This work has been submitted for possible publication}%
{Jacinto \MakeLowercase{\textit{et al.}}: PF-MPPI: A Sampling-Based Framework for Obstacle-Aware Target-Tracking in Cluttered Environments}

\maketitle

\begin{abstract}
Autonomous aerial target tracking in cluttered environments is challenging due to the need to balance real-time, perception-aware trajectory generation objectives with complex obstacle avoidance constraints under target motion uncertainty. To address this problem, we propose a sampling-based architecture that integrates a particle filter (PF) with a model predictive path integral (MPPI) controller for target motion prediction and visibility-aware target following. By incorporating an obstacle-aware target motion model with speed-dependent direction uncertainty, the method replaces a single deterministic target trajectory with a set of particle-based hypotheses for the target's state, from which collision-free predictions are sampled. An expected tracking cost is then computed by evaluating candidate MPPI rollouts against the trajectories derived from the top-weighted filter particles. The controller jointly optimizes for tracking, safety, visibility, and motion smoothness objectives. The proposed algorithm is implemented using JAX for GPU-accelerated execution and is compared with state-of-the-art alternatives through high-fidelity simulations using \textsc{NVIDIA\textsuperscript{\tiny\textregistered}} Isaac Sim with Pegasus Simulator. Finally, indoor flight experiments in a motion capture (MOCAP) arena with a real quadrotor further demonstrate the effectiveness of the proposed framework.
\end{abstract}

\begin{IEEEkeywords}
Aerial Systems: Perception and Autonomy, Motion Control, Collision Avoidance, Target Tracking.
\end{IEEEkeywords}

\section*{Supplementary Material}
\label{sec:supplementary_material}
\urlstyle{same}
\noindent\textbf{Code:} \href{}{Link provided upon manuscript acceptance.} \\
\noindent\textbf{Video:} \href{https://youtu.be/HgG-JzLEVVM}{https://youtu.be/HgG-JzLEVVM}

\section{Introduction}
\label{sec:introduction}
\IEEEPARstart{R}{ecent} advancements in aerial vehicle technology have made multirotor aircraft the premier tool for a diverse set of surveillance applications, inspection tasks, search-and-rescue missions and aerial cinematography \cite{ALCANTARA2021103778,bonattiFieldRobotics,9196703,9561948,fast_tracker_follow_up,elastric_tracker}. A particularly challenging subset of cinematography applications is target following in first-person view (FPV) flight, where the camera is rigidly attached to the aircraft \cite{fast_tracker_follow_up, elastric_tracker, 11696473, 9561948 , 8411468, reacter}. Unlike platforms with a stabilizing gimbal that isolates the sensor from the vehicle's movement, image stabilization must be achieved entirely through the smoothness of the flight trajectory to ensure stable footage.
\begin{figure}
    \centering
    \includegraphics[width=\linewidth]{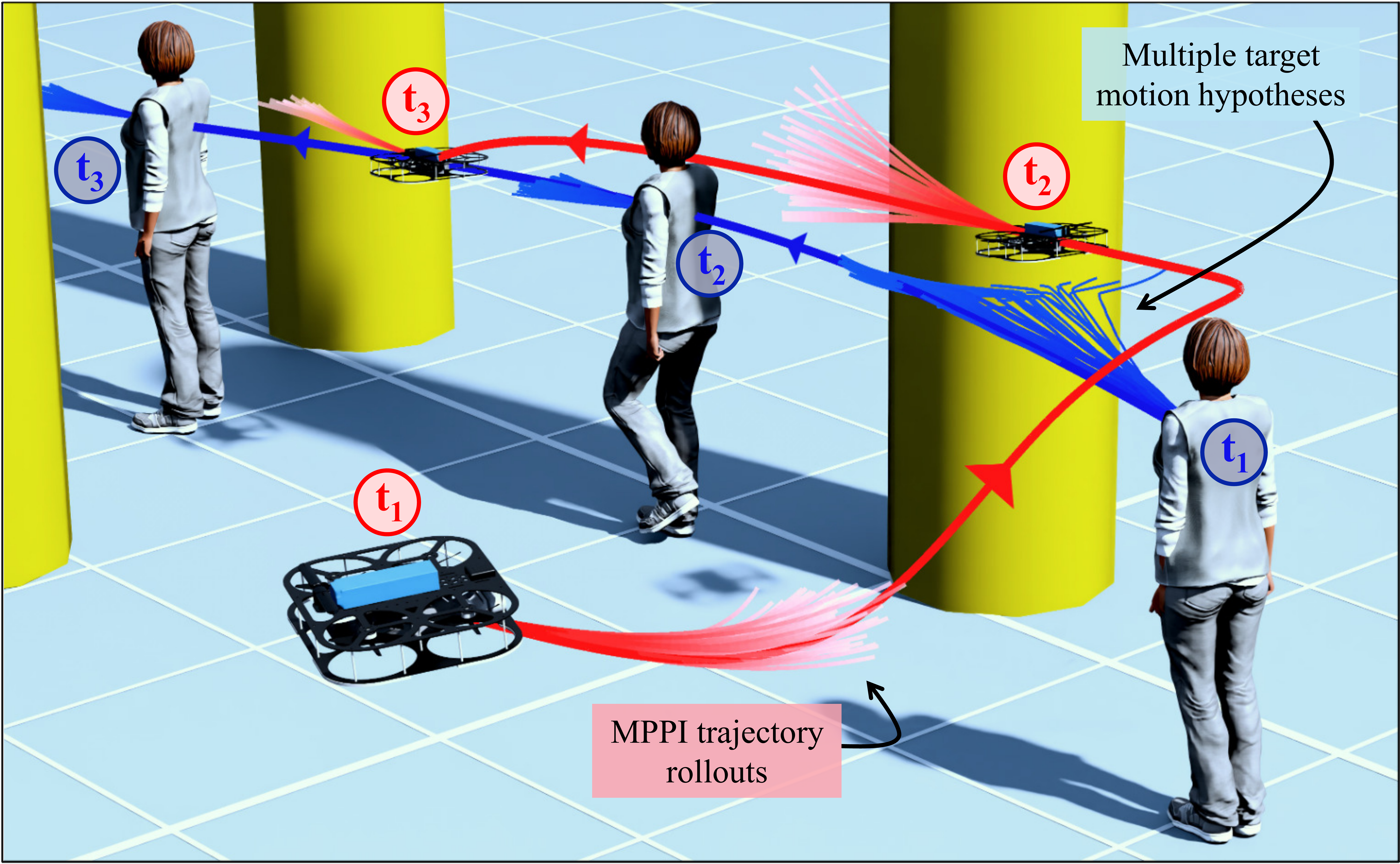}
    \vspace{-0.4cm}
    \caption{Illustration of the PF-MPPI framework tracking a human target in an environment with cylindrical obstacles using \textsc{NVIDIA\textsuperscript{\tiny\textregistered}} Isaac Sim and Pegasus Simulator. The system state is shown at three distinct time instants to illustrate the tracking progress. The target's executed trajectory is shown in dark blue, along with multiple target motion hypotheses. The MPPI trajectory rollouts are shown with red gradients, with the vehicle's actual executed trajectory in dark red.}
    \label{fig:illustration_pf_mppi_3d_sim}
\end{figure}

In such application scenarios, an unmanned aerial vehicle (UAV) is often required to autonomously track and chase a moving target, e.g. a person, navigating through unstructured and obstacle-dense environments that both the vehicle and the target are assumed to avoid \cite{bonattiFieldRobotics}. To perform such tasks, it is paramount for the vehicle to be able to distinguish the target being tracked from the surrounding environment, predict the target's future motion, and continuously re-plan and execute a smooth and collision-free trajectory. As such, prior works on target tracking and aerial cinematography have decoupled the goal of autonomously following a moving target into two distinct problems: target motion estimation and trajectory planning.

To address the problem of target tracking, UAVs usually rely on vision-based forward-facing onboard sensors to detect the target in image frames, from which pixels or unit-bearing vectors can be extracted and used as relative direction measurements between the vehicle and the target of interest. When only relative direction measurements are available, system observability and estimator convergence depend on the relative motion between the vehicle and the target being persistently exciting (PE), meaning trajectories must yield sufficient variation in the measured bearing vectors over time \cite{batista_bearing_filter_pe}. To alleviate these observability constraints, especially when the goal is to fly close to a target, vision-based relative measurements can be complemented with reliable distance information using depth sensors, such as LiDAR \cite{bonattiFieldRobotics}, stereo cameras \cite{9196703}, deep-monocular metric depth estimation \cite{Yin_2023_ICCV_deep_metric_estimation_zero_shot} or, when tracking a target of known dimensions, by estimating its relative size in the image \cite{8411468,spherical_target_tracking}. In the literature, these measurements are typically combined into a relative target position, which, along with a motion model assumption (such as constant target velocity with unmodeled accelerations absorbed into additive Gaussian process noise), is integrated into a recursive state-estimation framework, using filters such as the Kalman filter (KF) \cite{bonattiFieldRobotics} or particle filter (PF) \cite{probabilistic_robotics,11246328}, or more computationally intensive optimization-based approaches \cite{9561948,11696473}. While the constant inertial velocity model is commonly adopted as a standard baseline, from which multiple prediction steps are used to extrapolate the future motion of the target, this assumption can be highly inaccurate when the target of interest is, for example, a moving person capable of executing complex motions and changing direction abruptly.

Additionally, the integration of depth sensors allows for obtaining a dense mapping of nearby static obstacles in the surrounding environment, which can be stored in memory in the form of point clouds, voxel grids, Euclidean distance fields (EDFs), among other spatial representations \cite{bonattiFieldRobotics,9196703, 9561948}. These obstacle representations are usually leveraged in the motion planning phase, yet the information they provide is often neglected when estimating and predicting the target's future motion.

To address the problem of real-time trajectory planning for target-following in obstacle-dense environments, a primary requirement is the generation of a collision-free flight trajectory that keeps a safe distance from the target and maintains the target in the vehicle's field-of-view (FOV). In the context of FPV-style flight, the fixed camera's FOV changes with the vehicle's orientation, creating a motion-planning challenge. Because a multirotor is underactuated, its acceleration and braking maneuvers are tightly coupled to its pitch and roll angles \cite{8411468}. In scenarios where a target exhibits erratic ``stop-and-go'' behaviors, a controller that prioritizes only the relative distance to the target may require abrupt decelerations to avoid overshooting. This aggressive braking can lead to rapid pitch-back maneuvers, which in turn induce angular oscillations in the camera frame, resulting in visually unstable and unpleasant footage. Consequently, high-order motion smoothness is a fundamental requirement for the acquisition of cinematic footage in this flight modality.

Current literature typically addresses motion planning problems through a two-stage process: first, a collision-free coarse flight path or corridor search is performed (e.g., via RRT or graph-search methods), followed by either a trajectory optimization stage utilizing smooth curves such as B-splines or Bézier polynomials \cite{9561948,9452165,raptor,fast_tracker_follow_up}. Alternatively, nonlinear control-based strategies, such as modulation matrices \cite{8616899,10473149} or dissipative avoidance feedback \cite{lorena_avoidance_feedback} have also been proposed for reactive safe vehicle navigation in obstacle-dense environments. In parallel, control approaches have also been used to produce trailer-like behaviors in target-following applications \cite{trailer_pereira}, for image-based visual servoing (IBVS) applications \cite{spherical_target_tracking}, and for tracking points of interest in image-space using perception-aware model predictive control (MPC) \cite{8593739_pampc}. However, in control-based methods, these two objectives are commonly addressed separately: target-following controllers typically assume obstacle-free environments, and safe-navigation methods do not explicitly account for target-following requirements. 

While more recent sampling-based techniques, such as model predictive path integral (MPPI) control, are typically applied to trajectory tracking and collision-aware trajectory generation problems \cite{7989202,11386891,chen2026aeromppianchorguidedensembletrajectory,11417433}, they have already been extended to target-tracking problems, though still relying on a single nominal target state estimate \cite{11418655} rather than incorporating multiple probabilistically weighted target-motion hypotheses into the optimization process. This highlights the main limitation of traditional planning paradigms: the decoupling of the problems of target estimation and trajectory planning, treating the target's future state as a deterministic trajectory. This prevents the motion planner from accounting for the stochastic nature of the target motion and limits the ability to anticipate aggressive target maneuvers in complex environments. Therefore, there is the need for a framework that tightly couples the stochastic nature of target state estimation and motion prediction with a planner capable of generating aircraft trajectories that enforce smoothness and safety constraints in real-time.

\subsection{Contributions}
\label{subsec:contributions}
To address these challenges, we propose a sampling-based framework that tightly integrates a PF with an MPPI controller for target tracking in agile FPV flights, as shown in Fig.~\ref{fig:illustration_pf_mppi_3d_sim}. Our framework jointly optimizes for safety, perception, trajectory smoothness and target tracking objectives, while explicitly accounting for the uncertainty in the target's future motion.

The system leverages a rigidly attached onboard RGB-D camera to acquire relative target position measurements and construct a local point cloud, which is used to generate a smooth obstacle representation of the environment. To ensure robustness to abrupt changes in target motion and visual occlusions, we formulate a PF where each particle represents a hypothesis of the target position, speed, and heading. A key innovation of this work is an obstacle-aware motion model that leverages a modulation matrix \cite{8616899,10473149} to steer the particles away from obstacles, under the assumption that the target avoids collisions with the environment. This model is further refined by conditioning the target's velocity direction uncertainty on the estimated speed. At low-speed, the velocity direction uncertainty is highly dispersed to capture potential abrupt heading changes. Conversely, at high-speed, the distribution concentrates around the predicted heading of each particle, reflecting the reduced maneuverability of high-speed targets.

For real-time trajectory generation and vehicle control, we introduce an MPPI strategy that optimizes a multi-objective cost function. We bridge the gap between estimation and planning by leveraging the PF to generate a set of guiding virtual target trajectories from the highest-weighted particles, encoding multiple target motion hypotheses. By weighting the MPPI rollouts against these virtual trajectories, based on their associated likelihood probabilities, the framework steers the sampling distribution toward a subset of collision-free trajectories. This approach also helps to reduce the reliance on a large exploration gain and high number of rollouts to generate suitable tracking trajectories. Unlike conventional methods that decouple the flight path search from smooth trajectory generation, we jointly incorporate obstacle-avoidance, smoothness and FOV soft-constraints into the cost-function, ensuring a cinematic vehicle motion while satisfying safety and tracking requirements.

\begin{figure*}
    \centering
    \includegraphics[width=0.99\textwidth]{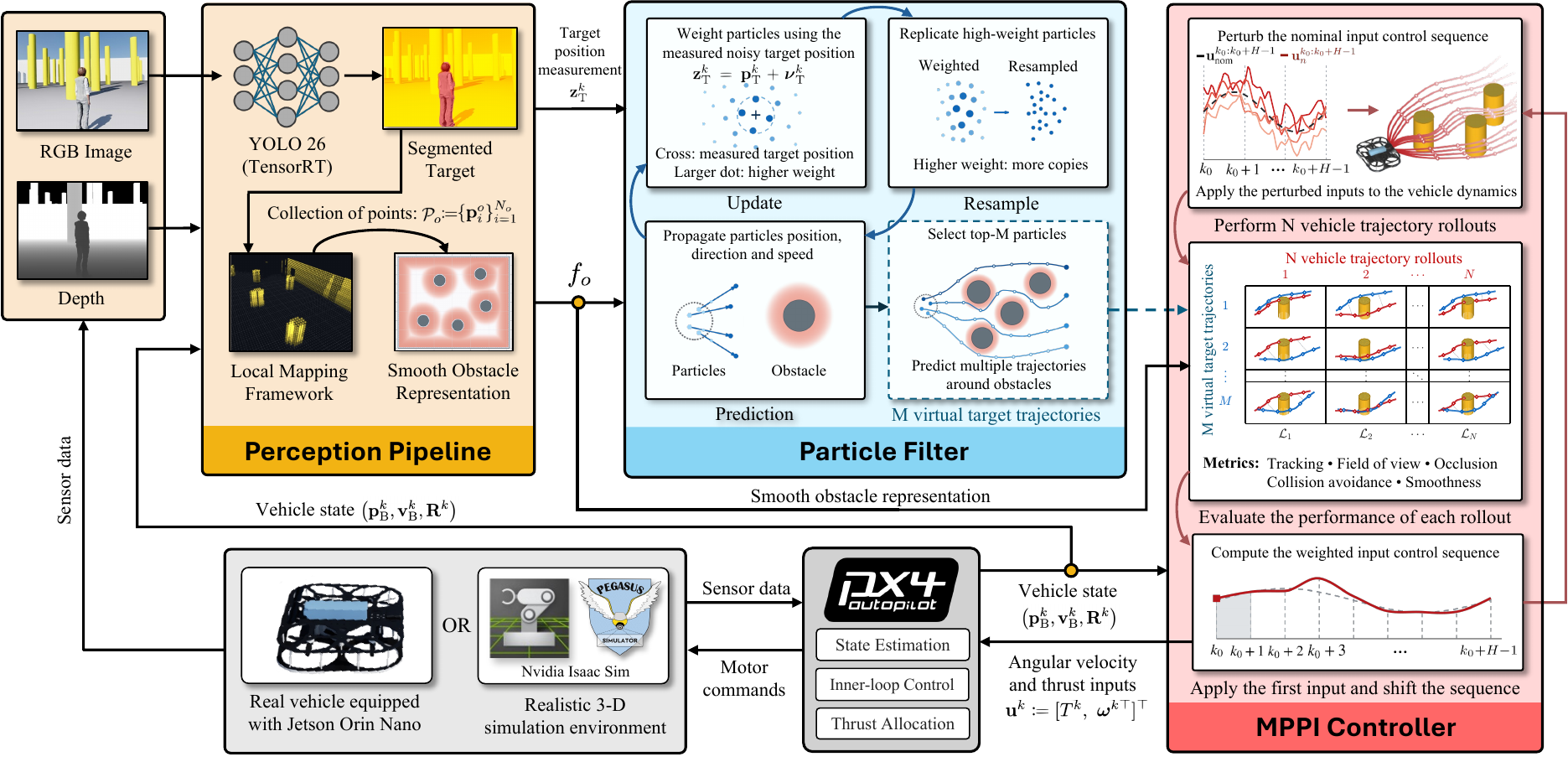}
    \vspace{-0.1cm}
    \caption{Overview of the proposed PF-MPPI architecture. The perception pipeline extracts target position measurements and a point cloud map from RGB-D data and the system state, which is then processed into a smooth obstacle representation. A PF uses both the target measurements and the obstacle representation to estimate the target's state via an obstacle-aware motion model.  Each particle represents a state hypothesis used to generate a set of obstacle-free virtual target trajectories. These trajectories, along with the obstacle representation guide the MPPI controller, which optimizes a multi-objective cost function. The resulting control input is then sent to the PX4 autopilot and applied to either a real or simulated vehicle.}
    \label{fig:proposed_system_architecture}
\end{figure*}

The proposed PF-MPPI framework is implemented in Python with JAX \cite{jax2018github} for GPU-accelerated execution and integrated with ROS 2 and the PX4 autopilot~\cite{px4}. The system is validated via high-fidelity 3-D simulations using \textsc{NVIDIA\textsuperscript{\tiny\textregistered}} Isaac Sim and Pegasus Simulator \cite{10556959} with a simulated human as the target, and compared against state-of-the-art baselines. Indoor flight experiments in a motion capture (MOCAP) arena using a quadrotor equipped with an \textsc{NVIDIA\textsuperscript{\tiny\textregistered}} Jetson Orin Nano and a rigidly attached camera further validate the proposed algorithm's performance and demonstrate its feasibility for onboard execution. The architecture of the complete system is illustrated in Fig.~\ref{fig:proposed_system_architecture}.

In summary, the main contributions of this work are:
\begin{itemize}
	\item \textbf{A PF-MPPI framework} that couples stochastic target estimation with sample-based control, allowing the vehicle to anticipate multiple target motion hypotheses;
	\item \textbf{An obstacle-aware target motion model} that combines an obstacle-field modulation matrix with speed-conditioned noise to predict complex target maneuvers in cluttered environments;
	\item \textbf{A multi-objective control formulation} that jointly optimizes for tracking, safety, target visibility and motion smoothness objectives while accounting for the underactuated multirotor dynamics.
\end{itemize}

\section{Smooth Obstacle Representation}
\label{sec:smooth_obstacle_representation}
The environment can be composed of complex surfaces, however onboard image processing systems typically yield a discrete, sample-based representation of nearby obstacles. To incorporate obstacle information into target motion prediction and trajectory planning, we construct a smooth distance representation from this discrete point cloud representation.

Consider a collection of points $\mathcal{P}_{o} \coloneqq \{\vect{p}_{i}^{o}\}_{i=1}^{N_o}$, with the number of points $N_o > 0$ and each point $\vect{p}^{o}_{i} \in \mathbb{R}^{3}$ is expressed in an inertial frame $\{\mathcal{I}\}$. To obtain a volumetric obstacle representation, each point is treated as a closed-ball with radius $R > 0$, according to
\begin{equation*}
    \overline{\mathcal{B}}\left(\vect{p}_{i}^{o}, R\right) \coloneqq \{\vect{p} \in \mathbb{R}^{3} : \|\vect{p} - \vect{p}_{i}^{o}\| \leq R \},
\end{equation*}
where $\| \cdot \|$ denotes the $l_2$-norm, yielding the obstacle set $\mathcal{O} \coloneqq \bigcup_{i=1}^{N_o} \overline{\mathcal{B}}\left(\vect{p}_{i}^{o}, R\right)$. The distance of an arbitrary position $\vect{p} \in \mathbb{R}^{3} \setminus \mathcal{O}$ to the obstacle boundary expressed in $\{\mathcal{I}\}$ is given by 
\begin{equation*}
    \text{dist}(\vect{p}, \partial \mathcal{O}) = \text{min}_{i=1,\ldots, N_o} \{ \| \vect{p} - \vect{p}^{o}_i\| - R\},
\end{equation*}
which is nondifferentiable at points equidistant from two or more obstacle points, where the gradient changes discontinuously. A smooth distance approximation can be computed by resorting to the Kreisselmeier-Steinhauser (KS) function, according to
\begin{equation}
    d(\vect{p}) \coloneqq -\varepsilon_s \log \left[\sum_{i=1}^{N_o} \exp \left(-\frac{\rho_i(\vect{p})}{\varepsilon_s}\right) \right] - R,
\end{equation}
where $\varepsilon_s \in \mathbb{R}_{> 0}$ is a softening parameter and the distance to each individual obstacle point center $\vect{p}_i^o$ is given by
\begin{equation}
    \rho_i(\vect{p}) \coloneqq \sqrt{\|\vect{p} - \vect{p}_i^o\|^2 + \delta^2},
\end{equation}
with $\delta \in \mathbb{R}_{>0}$, a small regularization term added for numerical robustness. The differentiability of $d(\vect{p})$ allows the computation of the gradient $\nabla d(\vect{p})$ used to provide a continuous estimate of the normal vector to the obstacles surface. As described in the following section, this direction is used to construct a modulation matrix, which steers the particle propagation away from the obstacles within the obstacle influence region, yielding obstacle-aware target motion predictions.

To ensure that the obstacle representation only affects the system dynamics when the vehicle or target are in close proximity to an obstacle boundary, we introduce a continuous function $f_o: \mathbb{R}^{3} \setminus \mathcal{O} \to [0, 1]$ that encodes the proximity of a point to the obstacle set, given by
\begin{equation}
    f_o(\vect{p}) 
    \coloneqq
    \begin{cases}
        1, & \text{ if } d<0\\
        \exp\left(\frac{1}{1-(d_{\text{obs}}/d(\vect{p}))^2}\right), & \text{ if } d \in [0, d_{\text{obs}})\\
        0 , & \text{ if } d \geq d_{\text{obs}}
    \end{cases},
    \label{eqn:smooth_obstacle_representation}
\end{equation}
where $d_{\text{obs}} \in \mathbb{R}_{>0}$ is a constant activation radius. This formulation provides a bounded measure of the obstacle proximity, allowing the target prediction and vehicle controller to apply a gradual penalty to trajectories closer to the obstacle boundary. For a given inertial position, $f_o=0$ represents an obstacle-free region, while $f_o \rightarrow 1$ denotes the region of influence close to the obstacle surface, as illustrated in Fig.~\ref{fig:modulation} (a). 
\section{Target Localization and Motion Prediction}
\label{sec:target_localization}
Target-motion prediction must account for the geometric constraints imposed by the obstacles in the environment and motion uncertainty. In this section, we first introduce an obstacle-aware model for target state motion estimation, and then embed it within a PF to represent motion uncertainty through multiple weighted particles. This representation accommodates the possibility of abrupt motion changes and alternative paths, which can yield non-Gaussian target state distributions in cluttered environments.

\subsection{Target Motion Model}
\begin{figure}
	\centering
	\subfloat[Obstacle influence field.]{%
		\includegraphics[height=0.503\columnwidth]
		{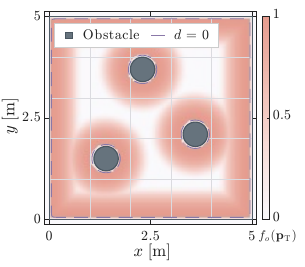}}%
	\hspace{0.003\columnwidth}%
	\subfloat[Velocity modulation.]{%
		\includegraphics[height=0.503\columnwidth]
		{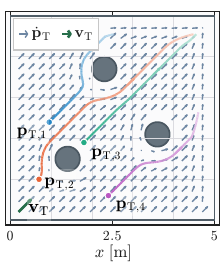}}
	\caption{Illustration of the obstacle influence and velocity modulation for a constant nominal velocity $\mathbf{v}_{\mathrm{T}}=[1,\,1,\,0]^{\top}\mathrm{m/s}$, represented with a green arrow. The gray circles indicate $d(\vect{p}_{\mathrm{T}})=0$ where the obstacle boundaries are sampled by a collection of discrete points. Blue arrows denote the corresponding velocity modulation at different points in the map.}
	\label{fig:modulation}
\end{figure}

Let $\vect{p}_{\mathrm{T}} \in \mathbb{R}^{3} \setminus \mathcal{O}$ represent the position of a target in the inertial frame $\{\mathcal{I}\}$, navigating in an obstacle-dense environment. To ensure physically plausible target motion predictions, the obstacle geometry is incorporated into a first-order kinematic model via a state-dependent modulation matrix, according to
\begin{equation}
    \dot{\vect{p}}_{\mathrm{T}} = \vectg{\Psi}(\vect{p}_{\mathrm{T}}, \vect{v}_\mathrm{T}) \vect{v}_\mathrm{T},
    \label{eqn:continuous_target_motion_model}
\end{equation}
where $\vect{v}_\mathrm{T} \in \mathbb{R}^{3}$ represents the target nominal velocity and $\vectg{\Psi}: \mathbb{R}^{3} \setminus \mathcal{O} \times  \mathbb{R}^{3} \to \mathbb{R}^{3 \times 3}$ is a modulation matrix function. It is defined as
\begin{equation}
    \vectg{\Psi}(\vect{p}_{\mathrm{T}}, \vect{v}_\mathrm{T}) \coloneqq \vect{I}_3 - f_{o}(\vect{p}_{\mathrm{T}}) \psi(\vect{n}, \vect{v}_\mathrm{T})\vect{n}\vect{n}^{\top},
    \label{eqn:modulation_matrix_definition}
\end{equation}
where the unit-normal to the obstacle boundary is given by
\begin{equation}
	\vect{n} \coloneqq \frac{\nabla d(\vect{p}_{\mathrm{T}})}{\|\nabla d(\vect{p}_{\mathrm{T}})\|} \in \mathbb{S}^{2} \text{ and } \psi(\vect{n}, \vect{v}_\mathrm{T}) \coloneqq \mathbb{I}_{\{\vect{n}^{\top}\vect{v}_\mathrm{T} < 0\}}
\end{equation}
is an indicator function such that $\psi = 1$ only when $\vect{n}^{\top}\vect{v}_\mathrm{T} < 0$, and zero otherwise. This formulation couples the target's motion to the environment geometry by encoding the knowledge that feasible trajectories remain within the obstacle-free area. The modulation matrix acts as a motion prior that deforms the target nominal velocity near the obstacle-set boundary when there is a velocity component negatively aligned with the obstacle normal, i.e. $\vect{n}^{\top}\vect{v}_\mathrm{T} < 0$, while leaving its motion unchanged in free space \cite{8616899,10473149}. Specifically, when the target is far away from the boundary $d(\vect{p}_{\mathrm{T}}) > d_{\text{obs}}$, $f_o = 0$ and $\vectg{\Psi}(\vect{p}_{\mathrm{T}}, \vect{v}_{\mathrm{T}}) = \vect{I}_3$. This behavior is further illustrated in Fig.~\ref{fig:modulation} (b), where the executed trajectory dynamics are deformed near the obstacles for the initial positions $\vect{p}_{\mathrm{T},1}$, $\vect{p}_{\mathrm{T},2}$ and $\vect{p}_{\mathrm{T},4}$. Notice that also $\vect{p}_{\mathrm{T},3}$ starts near an obstacle, but since at that point $\vect{n}^{\top}\vect{v}_\mathrm{T}=1$, then $\psi=0$ and $\vectg{\Psi}(\vect{p}_{\mathrm{T}}, \vect{v}_{\mathrm{T}}) = \vect{I}_3$, leading the nominal motion to be preserved. This continuous-time model forms the basis of the particle propagation introduced next. 

\subsection{Target-State Estimation with a Particle Filter}
\label{subsec:target_localization_with_a_particle_filter}
Following a standard PF formulation \cite{probabilistic_robotics}, we estimate the target state and predict its future motion using the prediction and measurement models defined below. Consider that each particle $i=1,\ldots,N_{p}$ represents a target-state hypothesis defined as
\begin{equation*}
    \hat{\vect{x}}_{\mathrm{T},i} 
    \coloneqq 
    \left(
        \hat{\vect{p}}_{\mathrm{T},i}, 
        \hat{\vect{h}}_{\mathrm{T},i}, 
        \hat{\vect{s}}_{\mathrm{T},i}
    \right) 
    \in 
    \left(\mathbb{R}^{3} \setminus\mathcal{O}\right)
    \times \mathbb{S}^{2} 
    \times \mathbb{R}_{\geq0} ,
\end{equation*}
representing the target position, velocity heading and speed belief. Since only target position measurements are assumed to be made available by the image processing system, the target nominal velocity is estimated jointly with the target position. Decomposing the target velocity into a unit-direction vector and speed allows a directional hypothesis to be retained for each particle as the speed approaches zero, while also enabling the process uncertainty in both the direction and speed to be modeled independently. Each particle also has an associated normalized weight $w_i \in [0, 1)$ that quantifies the likelihood of the associated state, and satisfies $\sum_{i=1}^{N_p}w_i = 1$.\\

\noindent\textit{Particle Propagation:}
Applying a forward Euler discretization to the continuous-time target model introduced in \eqref{eqn:continuous_target_motion_model}, the position of the $i$-th particle is propagated, according to 
\begin{equation}
    \hat{\vect{p}}_{\mathrm{T},i}^{k+1} \simeq \hat{\vect{p}}_{\mathrm{T},i}^{k} + \Delta t \vectg{\Psi}(\hat{\vect{p}}_{\mathrm{T},i}^{k}, \hat{\vect{v}}_{\mathrm{T},i}^{k}) \hat{\vect{v}}_{\mathrm{T},i}^{k},
    \label{eqn:discretized_modulation}
\end{equation}
where $\Delta t \in \mathbb{R}_{>0}$ is the discretization interval, and the velocity belief associated with each particle is reconstructed as
\begin{equation*}
    \hat{\vect{v}}_{\mathrm{T},i}^{k} = \hat{\vect{s}}_{\mathrm{T},i}^{k} \hat{\vect{h}}_{\mathrm{T},i}^{k}.
\end{equation*}

\noindent
For each particle, the process uncertainty is introduced independently for the target speed and the direction of motion. The particle speed is propagated according to
\begin{equation}
    \hat{\vect{s}}_{\mathrm{T},i}^{k+1} = \hat{\vect{s}}_{\mathrm{T},i}^{k}\exp\left(\varrho^{k}_{i}\right) \text{ with } \varrho^{k}_{i} \sim \mathcal{N}(0, \sigma_s^2),
    \label{eqn:speed_process_model}
\end{equation}
where $\sigma_{\text{s}} \in \mathbb{R}_{>0}$ corresponds to the speed standard deviation. This model ensures that the speed belief of each particle remains positive and centered around the speed of the previous iteration.

To represent the uncertainty of the velocity direction associated with each particle, we start by constructing the matrix $\vect{E}_i^{k} \in \mathbb{R}^{3\times 2}$ composed of orthogonal vectors describing the plane tangent to the unit-direction heading vector, satisfying
\begin{equation}
    \vect{E}_i^{k}\vect{E}_i^{k \top} = \vect{I}_3 - \hat{\vect{h}}_{\mathrm{T},i}^{k}\hat{\vect{h}}_{\mathrm{T},i}^{k\top}.
\end{equation}
A two-dimensional perturbation vector is then sampled from a normal distribution, and mapped onto the tangent space, according to 
\begin{equation}
    \vectg{\xi}_{i}^{k} = \vect{E}_i^{k} \vectg{\zeta}_{i}^{k} \text{ with } \vectg{\zeta}_{i}^{k} \sim \mathcal{N}\left(\vect{0}, \left(\sigma_{\perp}^{k}\right)^{2} \vect{I}_2\right),
\end{equation} 
where $\vectg{\xi}_{i}^{k} \in \mathcal{T}_{\hat{\vect{h}}_{\mathrm{T},i}^{k}} \mathbb{S}^{2}$ and $\sigma_{\perp}^{k}: \mathbb{R}_{\geq 0} \to [\sigma_{\text{min}}, \sigma_{\text{max}} ]$ denotes a time-varying standard deviation defined as a function of the particle's speed belief, according to
\begin{equation}
    \sigma_{\perp}^{k}(\hat{\vect{s}}_{\mathrm{T},i}^{k}) \coloneqq \sigma_{\text{min}} + \frac{\sigma_{\text{max}}-\sigma_{\text{min}}}{1+  \hat{\vect{s}}_{\mathrm{T},i}^{k}/s_0}.
\end{equation}
The parameters $\sigma_{\text{min}} \in \mathbb{R}_{>0}$ and $\sigma_{\text{max}} \in \mathbb{R}_{>0}$ define the lower and upper bounds of the directional standard deviation, respectively. For large speed beliefs $\sigma_{\perp} \simeq \sigma_{\text{min}}$ and, for speed beliefs near zero $\sigma_{\perp} \simeq \sigma_{\text{max}}$. The parameter $s_0 \in \mathbb{R}_{>0}$ adjusts the speed at which the transition between these two bounds occur. This representation reflects the intuition that a target moving at high-speeds, e.g. a human running, is less likely to make a sharp turn, while at low speeds it is more likely to change its moving direction abruptly. The perturbed direction vector is then obtained via the exponential map on the unit-sphere \cite{Lee2019-jv}, according to 
\begin{equation}
    \hat{\vect{h}}_{\mathrm{T},i}^{k+1} = \cos (\|\vectg{\xi}_{i}^{k}\|) \hat{\vect{h}}_{i}^{k} + \frac{\sin (\|\vectg{\xi}_{i}^{k}\|)}{\|\vectg{\xi}_{i}^{k}\|}\vectg{\xi}_{i}^{k}.
    \label{eqn:direction_process_model}
\end{equation}
\begin{figure*}
	\centering
	\subfloat[Nearly static target in an obstacle-free region.]{\includegraphics[width=0.33\textwidth]{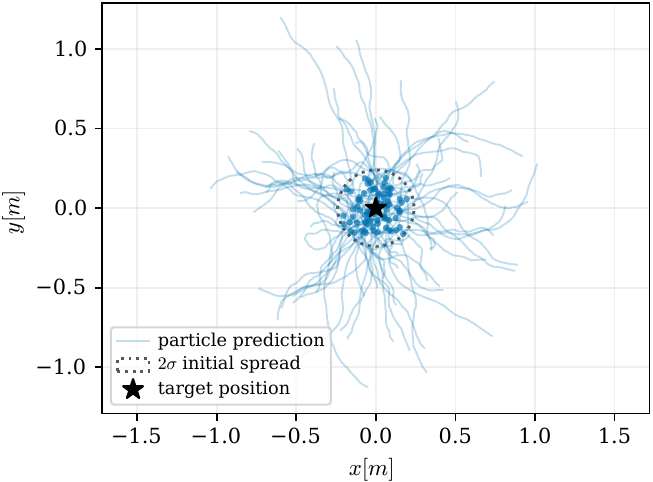}}%
	\hfill
	\subfloat[Target moving in an obstacle-free region.]{\includegraphics[width=0.33\textwidth]{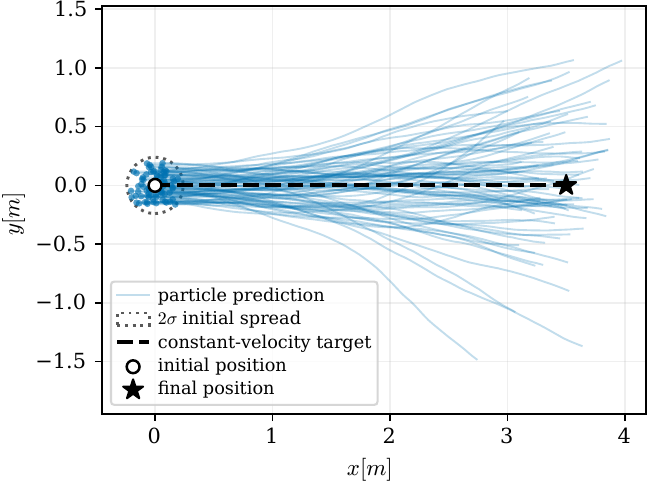}}%
	\hfill
	\subfloat[Obstacle-constrained target motion.]{\includegraphics[width=0.33\textwidth]{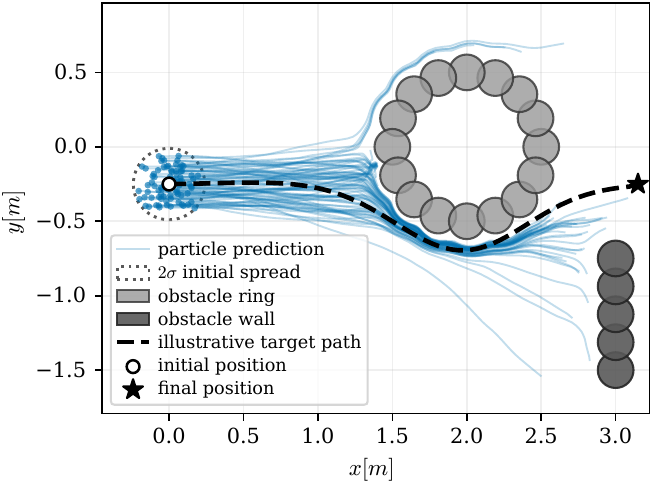}}%
	\caption{Illustration of the propagation of particle trajectory beliefs across three different scenarios, following a measurement update, over 63 steps with discretization interval of $\Delta t=$\SI{0.05}{\second}. The dashed lines represent the ground-truth, while the blue dots represent the initial particle positions. (a) For a nearly static target, the predicted trajectories spread uniformly across a circular distribution; (b) As the target speed increases, the speed belief narrows the direction perturbations, leading to predicted trajectories within a cone-shaped region; (c) Near obstacles, the motion model constrains the particles to feasible regions, leading the trajectory predictions to split into multiple multimodal hypotheses.}
	\label{fig:particle_filter_motion_prediction_examples}
\end{figure*}

The combination of the discretized obstacle modulation in \eqref{eqn:discretized_modulation} with the process models adopted for the target speed and direction, defined in \eqref{eqn:speed_process_model} and \eqref{eqn:direction_process_model} respectively, enables the particles to capture different motion behaviors and alternative paths around obstacles. By propagating the particles over multiple prediction steps, as illustrated in Fig. \ref{fig:particle_filter_motion_prediction_examples}, the resulting trajectories can represent non-Gaussian target motion distributions, which will be subsequently incorporated into the MPPI control formulation. 

In particular, for a nearly static target, Fig.~\ref{fig:particle_filter_motion_prediction_examples} (a) shows that the heading vector of each particle is perturbed with $\sigma_{\perp} \simeq \sigma_{\text{max}}$. The predicted trajectories tend, therefore, to spread uniformly in a circular distribution, i.e. the target is likely to move in any direction. When the target moves with constant velocity in a given direction, each particle is perturbed with a smaller standard deviation about its predicted heading, leading to trajectory predictions confined to a cone-shaped region, as shown in Fig.~\ref{fig:particle_filter_motion_prediction_examples} (b). In the presence of obstacles, the smooth obstacle modulation can split that cone into multiple trajectory hypotheses, according to Fig.~\ref{fig:particle_filter_motion_prediction_examples} (c).\\

\noindent\textit{Measurement Update and Resampling:} Upon receiving a measurement from the image processing system $\vect{z}_{\mathrm{T}}^k \in \mathbb{R}^{3} \setminus \mathcal{O}$, corresponding to the target position in the inertial frame $\{\mathcal{I}\}$, the particle weights are updated according to the measurement model
\begin{equation}
	\vect{z}_{\mathrm{T}}^k = \vect{p}_{\mathrm{T}}^k + \vectg{\nu}_{\mathrm{T}}^k \text{ with } \vectg{\nu}_{\mathrm{T}}^k \sim \mathcal{N}(\vect{0}, \vect{R}_{\vect{z}})
\end{equation}
where $\vect{R}_{\vect{z}} \in \mathbb{R}^{3\times3}$ is a definite-positive measurement covariance matrix. This measurement model assumes that the vehicle has sufficiently accurate estimates of its own position and attitude for their uncertainty to be neglected. The target position, initially expressed in the vehicle front-facing camera frame, is assumed to have been transformed into the inertial frame using the corresponding rotation and translation, as in \cite{elastric_tracker, 11696473}. The unnormalized weight of the $i$-th particle is then updated according to
\begin{equation}
    \resizebox{.436\textwidth}{!}{$
    w_i^{k} = w_i^{k-1} \exp \left[-\frac{1}{2} \left(\vect{z}_{\mathrm{T}}^k - \hat{\vect{p}}_{\mathrm{T},i}^{k} \right)^{\top}\vect{R}_{\vect{z}}^{-1} \left(\vect{z}_{\mathrm{T}}^k - \hat{\vect{p}}_{\mathrm{T},i}^{k}\right) \right].
    $}
\end{equation}

The posterior weights are subsequently re-normalized, and at each filtering step, the effective sample size is computed, according to
\begin{equation}
    N_{\text{eff}}^k = \frac{1}{\sum_{i=1}^{N_{\mathrm{p}}} (w_i^{k})^2}.
\end{equation}
When $N_{\text{eff}}^k < 0.5 \, N_{p}$ systematic resampling is performed, and the weights of each particle is reset to $w_i^{k} = 1/N_{p}$.
\section{Target Tracking with Obstacle Avoidance}
\label{sec:target_following_with_obstacle_avoidance} Vehicle trajectory generation and control must account for the uncertainty in the evolution of the target state as well as target visibility and obstacle avoidance requirements. In this section, we start by introducing the adopted discrete-time vehicle dynamics, and then formulate an MPPI control strategy that leverages the multi-step particle motion predictions introduced in the previous section. This formulation allows the controller to account for multiple target motion hypotheses and feasible collision-free trajectories, yielding a behavior that balances tracking, perception, motion smoothness and safety objectives.

\subsection{Discrete Multirotor System Model}
\label{subsection:discrete_multirotor_system_model}
Let $\vect{p}_{\mathrm{B}} \in \mathbb{R}^3$ and $\vect{v}_{\mathrm{B}} \in \mathbb{R}^3$ denote the position and velocity of the vehicle body frame $\{\mathcal{B}\}$ following a front-right-down (FRD) convention with respect to a north-east-down (NED) inertial frame $\{\mathcal{I}\}$. The discrete multirotor dynamics, at time instant $k+1$, are approximated near the hover condition by
\begin{equation}
\begin{cases}
    \vect{p}_{\mathrm{B}}^{k+1} &= \vect{p}_{\mathrm{B}}^{k} + \Delta t \, \vect{v}_{\mathrm{B}}^{k} + \frac{1}{2} \Delta t ^2 \vect{a}_{\mathrm{B}}^{k}\\
    \vect{v}_{\mathrm{B}}^{k+1} &= \vect{v}_{\mathrm{B}}^{k} + \Delta t \, \vect{a}_{\mathrm{B}}^{k} 
    \label{eqn:linear_system_dynamics}
\end{cases}
\end{equation}
where the inertial acceleration is defined according to
\begin{equation}
    \vect{a}_{\mathrm{B}}^{k} = \left(g -\frac{\mathrm{T}^{k}}{m} \vect{R}^{k}\right)\vect{e}_{3},
    \label{eqn:acceleration_equations_dynamics}
\end{equation}
where $\vect{e}_{3}=[0,0,1]^\top$ is a unit vector, $m\in \mathbb{R}_{>0}$ denotes the vehicle's mass, $\mathrm{T}^k \in \mathbb{R}_{\geq 0}$ denotes the total thrust, $g \approx 9.81\text{ms}^{-2}$ denotes the gravity acceleration, and $\vect{R}^{k} = [\vect{x}^k_{\mathrm{B}}, \, \vect{y}^k_{\mathrm{B}}, \, \vect{z}^k_{\mathrm{B}}] \in \mathrm{SO(3)}$ corresponds to the vehicle orientation. The orientation kinematics are propagated, according to
\begin{equation}
    \vect{R}^{k+1} = \vect{R}^{k} \exp \left(\Delta t\vectg{S}(\vectg{\omega}^{k})\right),
    \label{eqn:rotation_dynamics}
\end{equation}
where $\vectg{\omega}^{k} \in \mathbb{R}^{3}$ is the angular velocity of $\{\mathcal{B}\}$ with respect to $\{\mathcal{I}\}$ expressed in $\{\mathcal{B}\}$. The complete system state can be stored as a tuple $\vect{x}^{k} \coloneqq \left(\vect{p}_{\mathrm{B}}^{k}, \vect{v}_{\mathrm{B}}^{k}, \vect{R}^{k}\right)$, and the control input, at each step, is given by $\vect{u}^{k} \coloneqq [\mathrm{T}^{k}, \,\,  \vectg{\omega}^{k \top}]^{\top}$.

\subsection{Model Predictive Path Integral Control}
\label{subsection:MPPI_control}
MPPI is a stochastic predictive algorithm capable of optimizing multi-objective cost functions. Unlike gradient-based optimization algorithms typically adopted to solve receding-horizon control problems, MPPI relies on Monte Carlo sampling to explore the space of admissible control sequences \cite{11386891}. At each time-step $k=k_0$, the algorithm starts by sampling, in parallel, $N$ control input sequences over a prediction horizon of $H$ steps. Each individual sequence is obtained by perturbing a nominal control input given by
\begin{equation*}
    \vect{u}_{\text{nom}}^{k_0:k_0+H-1} \coloneqq \left(\vect{u}_{\text{nom}}^{k_0}, \hdots, \vect{u}_{\text{nom}}^{k_0+H-1}\right),
\end{equation*} 
with a sequence of perturbations $\vectg{\delta}_{n}^{k_0:k_0+H-1} = (\vectg{\delta}_n^{k_0}, \hdots, \vectg{\delta}_n^{k_0+H-1})$, for $n=1,\ldots,N$. Each perturbation $\vectg{\delta}_{n}^{k} \sim \mathcal{N}(\vect{0}, \vectg{\Sigma})$ is sampled from a normal distribution with covariance matrix given by 
\begin{equation*}
    \vectg{\Sigma}
    \coloneqq 
    \begin{bmatrix}
        \sigma_{\mathrm{T}}^2 & \vect{0}_{1 \times 3} \\
        \vect{0}_{3 \times 1} & \sigma_{\vectg{\omega}}^2 \vect{I}_3 
    \end{bmatrix} \in \mathbb{R}^{4 \times 4},
\end{equation*}
where $\sigma_{T} \in \mathbb{R}_{> 0}$ and $\sigma_{\vectg{\omega}} \in \mathbb{R}_{> 0}$ correspond to the total thrust and angular velocity standard deviations, respectively. Each perturbed control input sequence given by
\begin{equation}
    \vect{u}_n^{k_0:k_0+H-1} = \vect{u}_{\text{nom}}^{k_0:k_0+H-1} + \vectg{\delta}_{n}^{k_0:k_0+H-1},
\end{equation}
is subsequently used to perform a trajectory rollout by forward propagation of the discrete system dynamics introduced in \eqref{eqn:linear_system_dynamics}, \eqref{eqn:acceleration_equations_dynamics} and \eqref{eqn:rotation_dynamics}, with each trajectory rollout $n$ yielding the sequence of states $\vect{X}_{\mathrm{B},n} \coloneqq \{\vect{x}^{k}_{n}\}_{k=k_0}^{k_0+H}$.

For each rollout $n$, the associated cost function $\mathcal{L}_{n}$ is evaluated and the normalized weights $\varepsilon_n$ of each system trajectory are computed, according to
\begin{equation}
    \varepsilon_n = \frac{\exp \left(-\frac{1}{\kappa}\mathcal{L}_n - \nu \right)}{\sum_{p=1}^{N} \exp \left(-\frac{1}{\kappa}\mathcal{L}_{p} - \nu \right)}, \text{ for } n=1,\ldots, N,
\end{equation}
where $\nu = \text{min}_{n=1,\ldots,N} \{\mathcal{L}_n\}$ and $\kappa \in \mathbb{R}_{>0}$ is a temperature parameter such that low values of $\kappa$ assign higher weights to the best rollouts, while higher values of $\kappa$ distribute the weights more evenly across all the rollouts, leading to higher trajectory exploration. The final control input sequence is then computed as a weighted sum of the perturbed input sequences, according to
\begin{equation}
    \vect{u}^{k_0:k_0+H-1} = \vect{u}_{\text{nom}}^{k_0:k_0+H-1} + \sum_{n=1}^{N} \varepsilon_n \vectg{\delta}_{n}^{k_0:k_0+H-1}.
\end{equation}
At each optimization step, only the first input of the averaged control sequence is executed. The input sequence is then shifted forward by one time-step and used as the nominal sequence for the next optimization iteration. To initialize the algorithm, each input is set to $\vect{u}_{\text{nom}}^{k} = [\mathrm{T}_{\text{hover}} \,\, \vect{0}^{\top}]^{\top}$ for $k=k_0,\ldots,k_0+H-1$ with $\mathrm{T}_{\text{hover}}=mg$.

\subsection{Receding Horizon Cost Formulation}
\label{subsection:receding_horizon_planning}
The MPPI formulation optimizes a multi-objective cost function that balances target tracking, visibility, motion smoothness, occlusion and obstacle avoidance objectives. At each optimization iteration, the receding-horizon cost of each sampled vehicle trajectory $n$ is formulated as
\begin{equation*}
    \mathcal{L}_{n} = \mathcal{L}^{\text{track}}_{n} + \mathcal{L}^{\text{vis}}_{n} + \mathcal{L}^{\text{motion}}_{n} + \mathcal{L}^{\text{occ}}_{n} + \mathcal{L}^{\text{obs}}_{n} + \mathcal{L}_{n}^{\text{term}}.
\end{equation*}

\noindent\textit{Target Tracking Cost:}
\label{subsubsec:target_tracking_cost}
To compute the first term of the cost function, we first select the $M \leq N_{p}$ particles with the highest weights from the PF introduced in Section \ref{sec:target_localization}. Unlike other alternatives in the literature \cite{bonattiFieldRobotics,9196703,9561948,8411468} where the motion planner relies on a single target trajectory prediction and treats it as a deterministic future, we consider multiple weighted target motion hypotheses.

At each optimization iteration, the current state of the top $M$ particles is propagated forward for an horizon of $H$ steps, according to the target motion model introduced in \eqref{eqn:discretized_modulation}, \eqref{eqn:speed_process_model} and \eqref{eqn:direction_process_model}. Each particle $m$ with associated weight $w_m$ yields a virtual trajectory hypothesis with positions sequence $\hat{\vect{P}}_{\mathrm{T},m} \coloneqq \{\hat{\vect{p}}_{\mathrm{T},m}^k\}_{k=k_0}^{k_0+H}$ and normalized weight
\begin{equation}
    \pi_m = \frac{w_m}{\sum_{m=1}^{M} w_m}, \text{ for } m=1,\ldots,M.
\end{equation}

\begin{remark}
	To ensure the relative particle weights is preserved, even when $N_{\text{eff}}^k < 0.5 \, N_{p}$, the generation of the $M$ virtual target trajectories is always performed prior to the particle filter resampling step, where each particle weight is reset.
\end{remark}

\begin{figure*}
	\centering
	\subfloat[Vertical distance and FOV illustration.]{\includegraphics[width=0.492\textwidth]{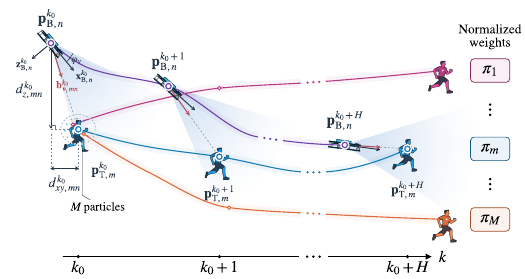}
	}%
	\hfill
	\subfloat[Horizontal distance and FOV illustration.]{\includegraphics[width=0.492\textwidth]{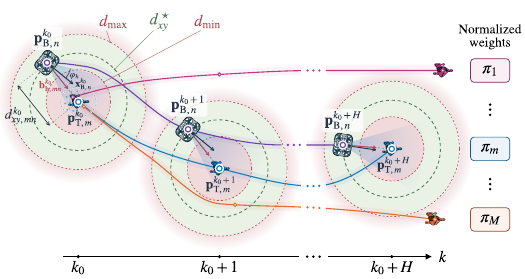}
	}%
	\caption{Illustration of the target-tracking and visibility costs over the prediction horizon. One vehicle rollout $n$ (purple) is evaluated against $M$ virtual target trajectory hypotheses, shown in pink, blue and orange with corresponding normalized weights. Blue cones represent the camera FOV. (a) Vehicle rollout $n$ reduces its vertical distance from the virtual target trajectory $m$, while increasing its separation from trajectories $1$ and $M$. (b) The vehicle rollout satisfies the horizontal distance bounds and FOV limits for trajectory $m$, while violating the distance bounds for trajectories $1$ and $M$, shown in pink and orange, respectively. This rollout may, therefore, achieve a low-weighted tracking and FOV costs when the virtual target trajectory $m$ has a dominant probability $\pi_m$.}
	\label{fig:tracking_distance_illustration}
\end{figure*}

At each step $k$ of the prediction horizon, for each vehicle trajectory rollout $n$, let the horizontal and vertical components of the relative distance between the vehicle position $\vect{p}^k_{\mathrm{B},n}$ and the $m$-th virtual target position $\hat{\vect{p}}^{k}_{\mathrm{T},m}$ be given by
\begin{equation}
    \begin{split}
        d^{k}_{xy, mn} &= \|\vectg{\Pi}_{\vect{e}_3}(\hat{\vect{p}}_{\mathrm{T},m}^{k} - \vect{p}_{\mathrm{B},n}^{k})\| \\
        d^{k}_{z, mn} &= \vect{e}_3^{\top}(\hat{\vect{p}}_{\mathrm{T},m}^{k} - \vect{p}_{\mathrm{B},n}^{k}),
    \end{split}
\end{equation}
where $\vectg{\Pi}_{\vect{e}_3} = \vect{I}_3 - \vect{e}_3 \vect{e}_3^{\top}$ is an orthogonal projection matrix that projects a vector onto the plane orthogonal to $\vect{e}_3$, i.e. the $xy$-plane. With a fixed forward-looking camera, a tracking objective based on a single 3-D distance $d^{k}_{mn} = \|\hat{\vect{p}}_{\mathrm{T},m}^{k} - \vect{p}_{\mathrm{B},n}^{k}\|$ would allow for the convergence of the vehicle to any point on a sphere of desired radius, centered at the target position, however it would be incompatible with the vehicle dynamics and visibility objectives introduced next. 

To penalize large deviations from a desired horizontal distance $d_{xy}^{\star} \in \mathbb{R}_{>0}$ and a zero vertical offset relative to the target, the tracking cost of each trajectory rollout $n$ is defined as a weighted average over the $M$ target motion hypotheses, according to
\begin{equation}
\resizebox{.436\textwidth}{!}{$
\begin{aligned}
    \mathcal{L}_{n}^{\text{track}} =& \sum_{m=1}^{M} \pi_{m} \sum_{k=k_0}^{k_0+H-1} \gamma_k \Big[\lambda_{xy} \left| d^{k}_{xy, mn} -d^{\star}_{xy} \right|^{2} + \lambda_z \left|d^{k}_{z, mn} \right|^{2} \\
    &+ \underbrace{\lambda_{\text{lim}}\left([d_{\text{min}} - d^{k}_{xy, mn}]_{+}^{2} + [d^{k}_{xy, mn} - d_{\text{max}}]_{+}^{2}\right)}_{\text{distance soft-constraints}} \Big] ,
\end{aligned}$}
\label{eqn:tracking_cost}
\end{equation}
where $[\,\cdot \,]^{2}_{+} \! = \! \text{max}(0, \,\cdot \,)^{2}$, $\lambda_{\bullet} \! \in \! \mathbb{R}_{>0}$ are cost weights and $\gamma_{k} \coloneqq e^{-\alpha (k-k_0)}, \alpha \in \mathbb{R}_{>0}$, is a discount factor, assigning greater weight to near-term tracking performance in the running cost. To define a minimum and maximum allowed horizontal distance to the target, we introduce soft-constraints with the weight assigned to  $\lambda_{\text{lim}}$ being much larger than $\lambda_{xy}$, such that trajectories that violate the inequality $d_{\text{min}} \! < \! d^{k}_{xy, mn} \! < \! d_{\text{max}}$ are highly penalized. The tracking cost of each rollout $n$ relative to the $m$-th virtual target is weighted by the corresponding weight $\pi_m$, such that higher penalties are scaled with the likelihood of the predicted target trajectory. The vertical and horizontal tracking cost components are illustrated in Fig.~\ref{fig:tracking_distance_illustration} (a) and (b), respectively. It is also illustrated that a given vehicle rollout can favor the most probable target hypothesis without satisfying every hypothesis equally. \\

\noindent\textit{Target Visibility Cost:}
\label{subsubsec:target_visibility_cost}
To ensure the target remains within the camera FOV, the visibility cost is also separated into horizontal and vertical components. Let $\varphi_{v}$ and $\varphi_{h} \in (0, \pi/2)$ denote the vertical and horizontal camera half-angles, according to Fig.~\ref{fig:tracking_distance_illustration} (a) and (b), respectively. Consider also that the camera optical axis coincides with the vehicle $\vect{x}_{\mathrm{B}}$-axis. For the $n$-th trajectory rollout and $m$-th virtual target trajectory at step $k$, the relative direction between the vehicle and the target is given by 
\begin{equation}
    \vect{b}_{mn}^{k} \coloneqq \frac{\hat{\vect{p}}^{k}_{\mathrm{T},m} - \vect{p}^{k}_{\mathrm{B},n}}{\|\hat{\vect{p}}^{k}_{\mathrm{T},m} - \vect{p}^{k}_{\mathrm{B},n}\|} \in \mathbb{S}^{2}.
    \label{eqn:bearing_inertial_mn}
\end{equation}
This bearing vector can then be projected into the vertical- and horizontal-plane directions, according to
\begin{equation}
    \vect{b}_{\vect{v},mn}^{k} = \frac{\vectg{\Pi}_{\vect{y}^{k}_{\mathrm{B},n}}\vect{b}_{mn}^{k}}{\|\vectg{\Pi}_{\vect{y}^{k}_{\mathrm{B},n}}\vect{b}_{mn}^{k}\|}
    \text{ and } 
    \vect{b}_{\vect{h},mn}^{k} = \frac{\vectg{\Pi}_{\vect{z}^{k}_{\mathrm{B},n}}\vect{b}_{mn}^{k}}{\|\vectg{\Pi}_{\vect{z}^{k}_{\mathrm{B},n}}\vect{b}_{mn}^{k}\|},
\end{equation}
where $\vect{y}^{k}_{\mathrm{B},n}$ and $\vect{z}^{k}_{\mathrm{B},n}$ denote the corresponding vehicle axis. The alignment between the camera center axis and the bearing vector can then be computed by the dot product between these vectors and the vehicle $\vect{x}_{\mathrm{B}}$-axis, according to
\begin{equation}
    \begin{split}
        \ell_{\mathrm{v},mn}^{k} &= \vect{x}_{\mathrm{B},n}^{k\top}\vect{b}_{\vect{v},mn}^{k}\\
        \ell_{\mathrm{h},mn}^{k} &= \vect{x}_{\mathrm{B},n}^{k\top}\vect{b}_{\vect{h},mn}^{k}.\\
	\end{split}
\end{equation}
When the vertical and horizontal bearing vectors are aligned with the camera optical axis, we have $\ell_{\mathrm{v},mn}^{k} = \ell_{\mathrm{h},mn}^{k} = 1$. This corresponds to having target $m$ appear centered in the image plane at time-instant $k$. 

The visibility cost associated with each trajectory rollout $n$ can be computed as a weighted average of the vertical and horizontal misalignment between the vehicle attitude and the bearing vector over the prediction horizon, according to
\begin{equation}
\resizebox{.436\textwidth}{!}{$
\begin{aligned}
    \mathcal{L}_{n}^{\text{vis}} =& \sum_{m=1}^{M} \pi_{m}\sum_{k=k_0}^{k_0+H-1} \gamma_k \Big[ \lambda_{\mathrm{v}}(1-\ell_{\mathrm{v},mn}^{k}) + \lambda_{\mathrm{h}}(1-\ell_{\mathrm{h},mn}^{k})\\
    +& \underbrace{\lambda_{\text{fov}} \left([\cos(\varphi_v) - \ell_{\mathrm{v},mn}^{k}]_{+}^{2} + [\cos(\varphi_{h}) - \ell_{\mathrm{h},mn}^{k}]_{+}^{2} \right)}_{\text{FOV soft-constraints}}\Big].
\end{aligned}$}
\end{equation}
Analogously to the tracking cost, the first terms penalize deviations of the target from the center of the image plane, while soft-constraints are introduced, with the weight $\lambda_{\text{fov}}$ being much larger than $\lambda_{\mathrm{v}}$ and $\lambda_{\mathrm{h}}$, to penalize trajectories that violate the camera FOV limits. 

Near the hover state, the horizontal visibility penalties will mostly shape the yaw-rate inputs, while the vertical penalties will have the most impact in the optimized vehicle's roll- and pitch-rate, as well as the total thrust control inputs.\\

\noindent\textit{Motion Smoothness Cost:}
\label{subsubsec:motion_smoothness_cost}
The underactuated nature of multirotor vehicles, combined with the goal of tracking a target that can stop moving abruptly, means that aggressive decelerations can produce unpleasant footage due to pitch-back maneuvers, even if the target remains in the camera FOV. To promote smooth trajectories that remain near the hover state, we introduce a motion cost obtained from the sum of two terms:
\begin{equation*}
	\mathcal{L}_{n}^{\text{motion}} = \mathcal{L}_{n}^{\text{smooth}} + \mathcal{L}^{\text{hover}}_{n}.
\end{equation*}

The first term penalizes the difference between consecutive states and system inputs, and is given by
\begin{equation}
\resizebox{.436\textwidth}{!}{$
\begin{aligned}
    \mathcal{L}_{n}^{\text{smooth}} =& \sum_{k=k_0}^{k_0+H-1} \gamma_k \Big[\lambda_{\Delta\vect{v}} \| \vect{v}_{\mathrm{B},n}^{k+1} - \vect{v}_{\mathrm{B},n}^{k} \|^{2} 
    + \lambda_{\Delta\vect{R}} \|\vect{e}_{\vect{R}_n}^{k}\|_{\mathrm{F}}^{2}\\
    &+ \lambda_{\Delta\mathrm{T}}|\mathrm{T}_{n}^{k} - \mathrm{T}_{n}^{k-1}|^{2} + \lambda_{\Delta\vectg{\omega}} \|\vectg{\omega}_{n}^{k} - \vectg{\omega}_{n}^{k-1}\|^{2}\Big],
\end{aligned}$}
\end{equation}
where $\vect{e}_{\vect{R}_n}^{k} = \vect{R}_{n}^{k \top}\vect{R}_{n}^{k+1} - \vect{I}$ and $\| \cdot \|_{\mathrm{F}}$ denotes the Frobenius norm. The first control input difference compares that candidate thrust and angular-rate controls at $k=k_0$ with the previously applied control inputs in the last optimization iteration at $k=k_0-1$.

To penalize large control inputs and deviations from the hover state where the discrete quadrotor model adopted is valid, the second term is defined according to
\begin{equation}
\begin{split}
    \mathcal{L}_{n}^{\text{hover}} =& \sum_{k=k_0}^{k_0+H-1} \gamma_k \Big[ \lambda_{\vectg{\omega}_{xy}}\|\vect{\Pi}_{\vect{e}_3}\vectg{\omega}_{n}^{k}\|^{2} + \lambda_{\vectg{\omega}_{z}}|\vect{e}_{3}^{\top}\vectg{\omega}_{n}^{k}|^{2}\\
    &+ \lambda_{\vect{v}}\|\vect{v}^{k}_{\mathrm{B},n}\|^{2} + \lambda_\mathrm{T} |\mathrm{T}_{n}^{k} - \mathrm{T}_{\text{hover}}|^{2} \Big].
\end{split}
\end{equation}
The weight of $\lambda_{\vect{v}}$ controls the virtual drag added to the system, making it less reactive to abrupt target position changes. Separate weights are assigned to angular motions about the $xy$- and $z$-axis, ensuring consistency with the target tracking and FOV objectives. A weight configuration where $\lambda_{\vectg{\omega}_{xy}} \gg \lambda_{\vectg{\omega}_{z}}$ with large $\lambda_{\vectg{\omega}_{xy}}$ promotes smooth FPV-like motions characterized by small roll- and pitch-rate maneuvres coupled with a yaw motion around the target when its speed decreases abruptly. When combined with low values for $\lambda_\mathrm{T}$ and $\lambda_z$, introduced in \eqref{eqn:tracking_cost}, the vehicle is allowed to sacrifice its vertical alignment with the target and climb while performing pitch-forward maneuvers, ensuring smooth footage while keeping the target in the FOV and near the image center, as demonstrated in Fig.~\ref{fig:tracking_distance_illustration} (a) at time $k=k_0+1$.\\

\begin{figure}
	\centering
	\includegraphics[width=0.495\textwidth]{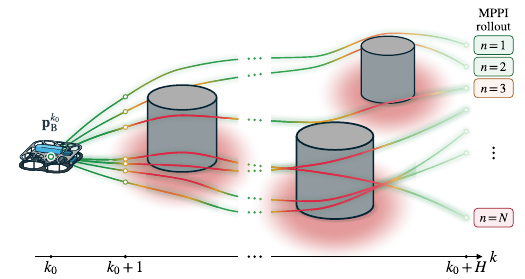}%
	\caption{Illustration of obstacle avoidance cost for $N$ MPPI trajectory rollouts. Gray cylinders surrounded by a red gradient represent obstacles and their smooth representation. Trajectory colors transition from green to red as the obstacle cost increases, with intersections where $f_o=1$ generating a higher collision penalty. The trajectory colors fade along the prediction horizon to illustrate the effect of the temporal discount factor, where predicted obstacle intersections at time $k=k_0$ have higher weight than at later time.}
	\label{fig:obstacle_costs}
\end{figure}

\noindent\textit{Obstacle Avoidance Cost:}
\label{subsubsec:obstacle_avoidance_cost}
To penalize trajectories with insufficient obstacle clearance, the smooth obstacle representation introduced in Section \ref{sec:smooth_obstacle_representation} is leveraged once more, according to
\begin{equation}
    \mathcal{L}_{n}^{\text{obs}} = \sum_{k=k_0}^{k_0+H-1} \gamma_k \Big[\lambda_{\text{obs}} f_{o}\left(\vect{p}_{\mathrm{B},n}^{k}\right) + \lambda_{\text{col}} \mathbb{I}_{\{f_{o}(\vect{p}_{\mathrm{B},n}^{k}) = 1\}}\Big],
\end{equation}
where $f_o(\cdot)$ denotes the smooth local obstacle representation introduced in \eqref{eqn:smooth_obstacle_representation}, and the indicator function is defined as
\begin{equation*}
	\mathbb{I}_{\{f_{o}(\vect{p}_{\mathrm{B},n}^{k}) = 1\}} 
	\coloneqq
	\begin{cases}
		1, & \text{ if } f_{o}(\vect{p}_{\mathrm{B},n}^{k}) = 1\\
		0, & \text{otherwise}
	\end{cases}.
\end{equation*}
As introduced in Section \ref{sec:smooth_obstacle_representation}, the smooth obstacle representation function is only active, i.e. its output is non-zero, in the vicinity of the obstacle boundary. Therefore, $\lambda_{\text{obs}}$ is a large-weight that progressively penalizes trajectories that get near obstacles. An additional large penalty $\lambda_{\text{col}}$ is applied to trajectories in which a collision with an obstacle was detected, i.e. $f_{o}(\vect{p}_{\mathrm{B},n}^{k}) = 1$. This ensures the obstacle avoidance objective dominates the tracking, visibility and smoothness terms in near-collision situations, according to Fig.~\ref{fig:obstacle_costs}. \\

\begin{figure}
	\centering
	\includegraphics[width=0.495\textwidth]{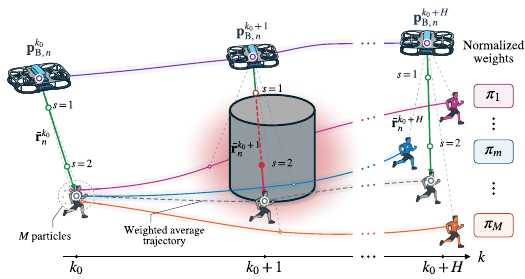}%
	\caption{Illustration of the occlusion cost for a single vehicle rollout $n$, using $S=2$ samples per ray. Colored trajectories represent multiple virtual target trajectory hypotheses with normalized weights $\pi_m$ and the dashed gray trajectory denotes their weighted average. At each prediction step, the smooth obstacle field is sampled along the vector $\bar{\vect{r}}_n^{k}$ from the vehicle to the average target position. The color of this vector transitions from green to red at step $k=k_0+1$ indicating higher occlusion cost.}
	\label{fig:occlusion_costs}
\end{figure}

\noindent\textit{Occlusion Cost:}
\label{subsubsec:line_of_sight_occlusion_cost}
To promote line-of-sight visibility, and prevent an obstacle from remaining in-between the vehicle and a nearly static target, an occlusion cost is added. However, exact evaluation of a line-of-sight visibility criteria would require performing exhaustive ray-tracing for every pair of virtual target trajectory and vehicle rollout $(m,n)$, for every time step $k$ of the prediction horizon. This would be computationally infeasible for real-time execution. We therefore, propose an heuristic approximation of this criteria by sampling, at each time step $k$, the line segment from the rollout position $\vect{p}_{\mathrm{B},n}^{k}$ to  $\vect{p}_{\mathrm{B},n}^{k} + \bar{\vect{r}}_n^{k}$, where
\begin{equation}
	\bar{\vect{r}}_n^{k} = \sum_{m=1}^{M} \pi_m d_{mn}^{k} \vect{b}_{mn}^{k}
\end{equation}
is the weighted average of the displacement vectors from the rollout position to all the $M$ virtual target positions. The resulting occlusion cost is given by
\begin{equation}
    \mathcal{L}_{n}^{\text{occ}} = \frac{\lambda_{\text{occ}}}{S} \sum_{k=k_0}^{k_0+H-1} \sum_{s=1}^{S} \gamma_k f_o\left(\vect{p}_{\mathrm{B},n}^{k} + \alpha_s \bar{\vect{r}}_n^{k} \right), 
\end{equation}
where $S \in \mathbb{N}_{>0}$ is the number of samples per segment, and $\alpha_s = (s-0.5)/S$ for $s=1,\hdots, S$ places each sample at the midpoint of each sub-segment, according to Fig.~\ref{fig:occlusion_costs}. We use the smooth obstacle representation once more, so that only samples for which $f_o > 0$ contribute to the occlusion cost.\\

\noindent\textit{Terminal Cost:} 
\label{subsubsec:terminal_cost}
To promote trajectories that reach the desired tracking distance at the end of the prediction horizon $H$, we introduce the following terminal cost
\begin{equation}
\resizebox{.435\textwidth}{!}{$
\begin{aligned}
     \mathcal{L}_{n}^{\text{term}} =& \lambda_{\text{term}} \sum_{m=1}^{M} \pi_{m} \left( \left| d^{k_0+H}_{xy, mn} -d^{\star}_{xy} \right|^{2}  + \left|d^{k_0+H}_{z, mn} \right|^{2} \right).
\end{aligned}$}
\label{eqn:terminal_cost}
\end{equation}
The weight $\lambda_{\text{term}}$ allows adjusting the emphasis placed on the desired tracking configuration at step $k=k_0+H$ relative to the discounted running costs.
\section{Simulation Results}
\label{sec:simulation_results}
In this section, we present realistic simulation results that illustrate the performance of the proposed target-tracking framework. We begin by describing practical implementation details of the PF-MPPI algorithm and the perception pipeline. This is followed by a brief description of the simulation environments adopted and a detailed performance analysis, including a comparison with other state-of-the-art methods proposed in the literature.
\begin{figure*}
	\centering    
	\begin{minipage}[t]{0.492\textwidth}
		\vspace{0pt}
		\centering
		\subfloat[Synthetic environment featuring $40$ -- $75$ randomly placed vertical cylinders, used to ensure robustness across varying obstacle densities and layouts.\label{subfig:vertical_cylinders}]{%
			\includegraphics[width=\textwidth]
			{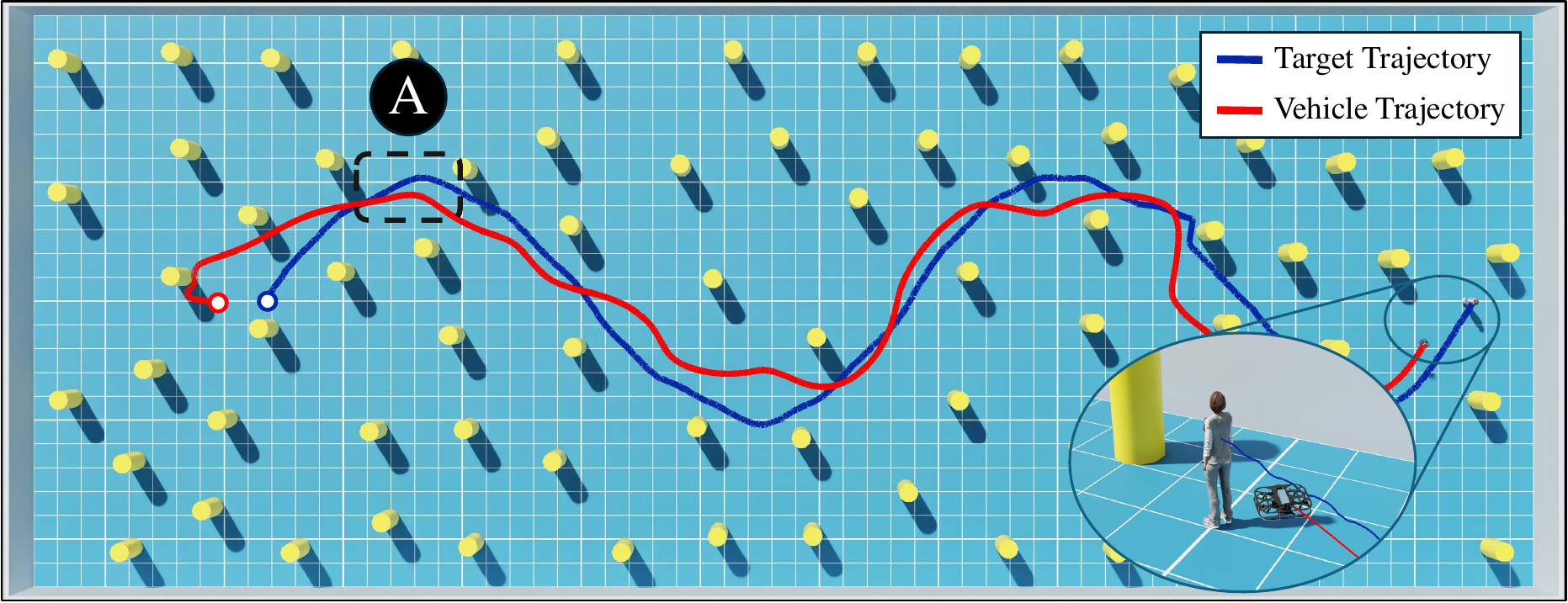}%
		}
	\end{minipage}%
	\hfill
	\begin{minipage}[t]{0.492\textwidth}
		\vspace{0pt}
		\centering
		\subfloat[High-fidelity forest environment with diverse 3-D models (e.g. trees, rocks, and bushes), presenting a more challenging scenario for obstacle avoidance.\label{fig:experiment_map}]{%
			\includegraphics[width=\textwidth]
			{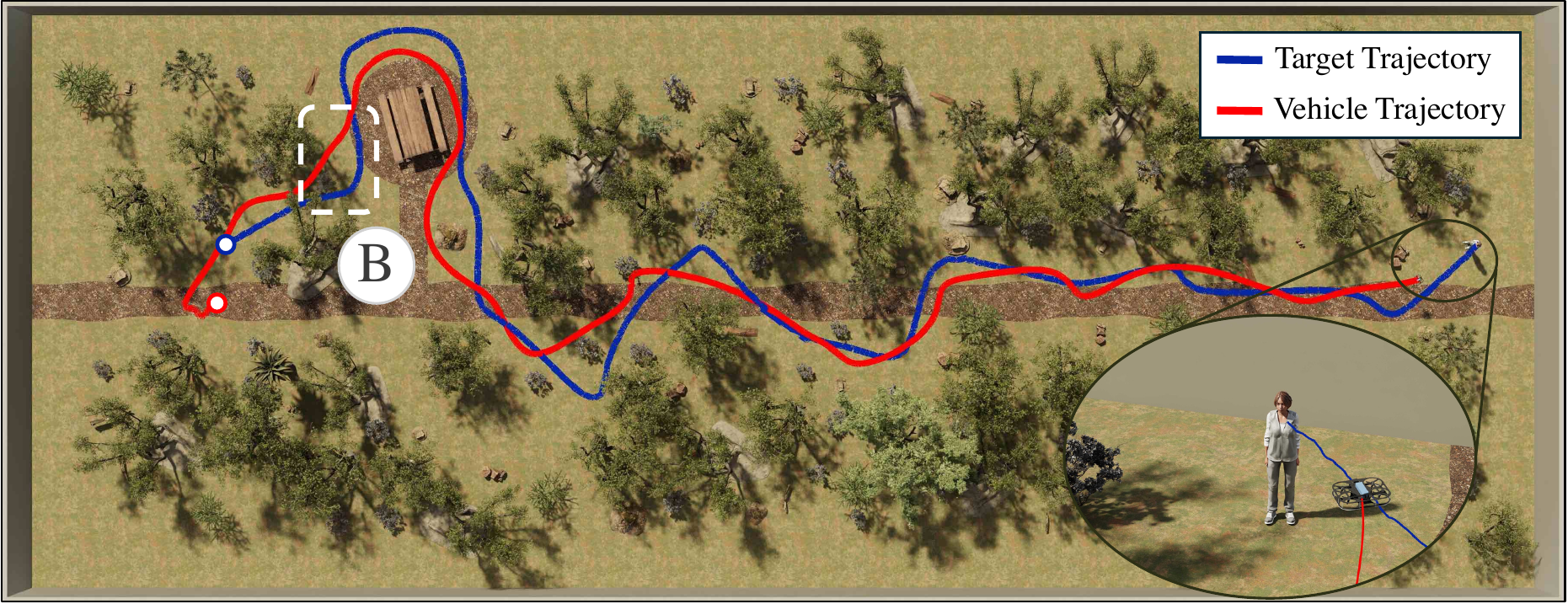}%
		}
	\end{minipage}
	\par\vspace{1mm}
	\subfloat[Third-person perspective.]{%
		\includegraphics[width=0.238\textwidth]
		{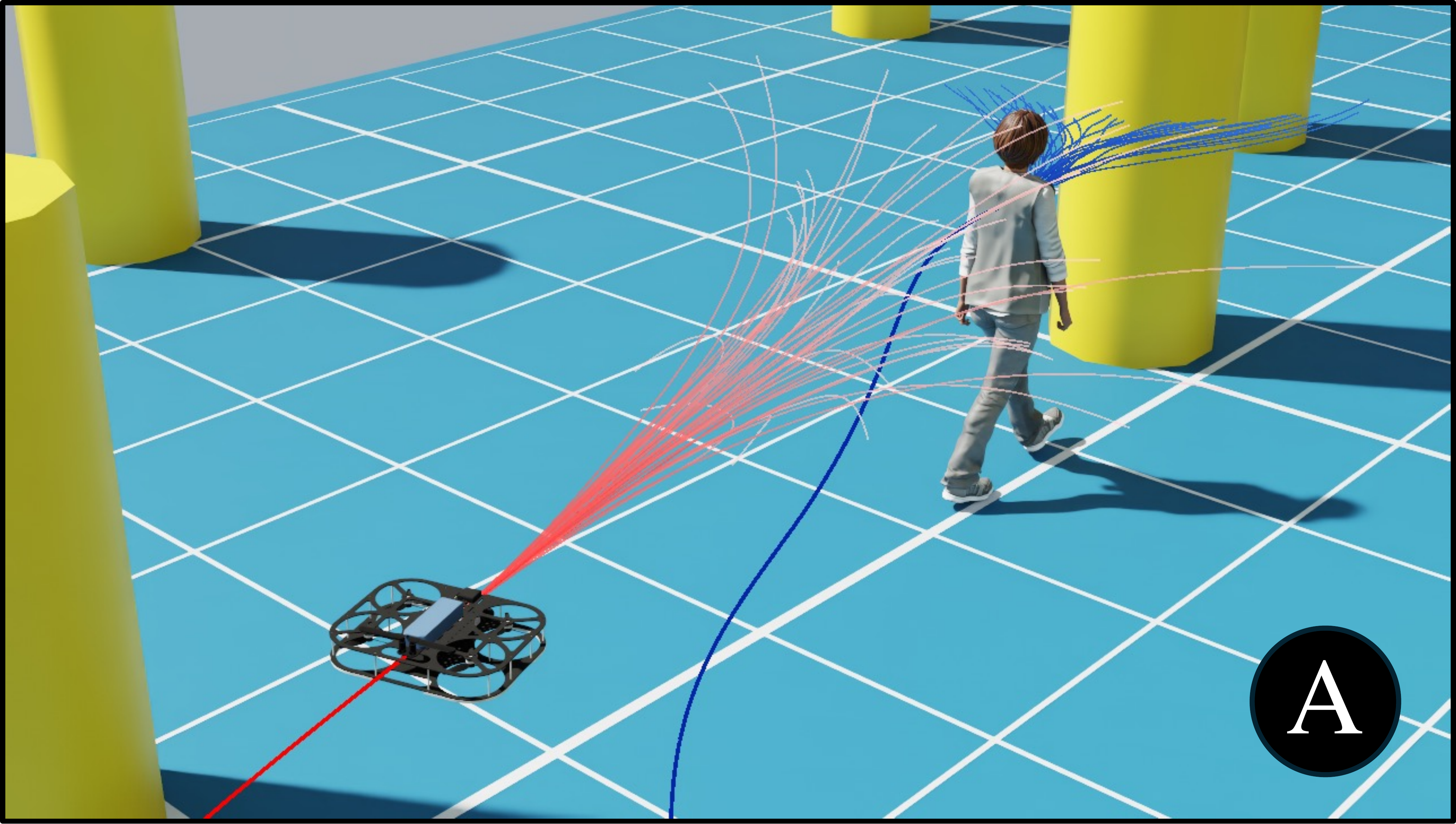}%
	}%
	\hfill
	\subfloat[Vehicle FPV perspective.]{%
		\includegraphics[width=0.238\textwidth]
		{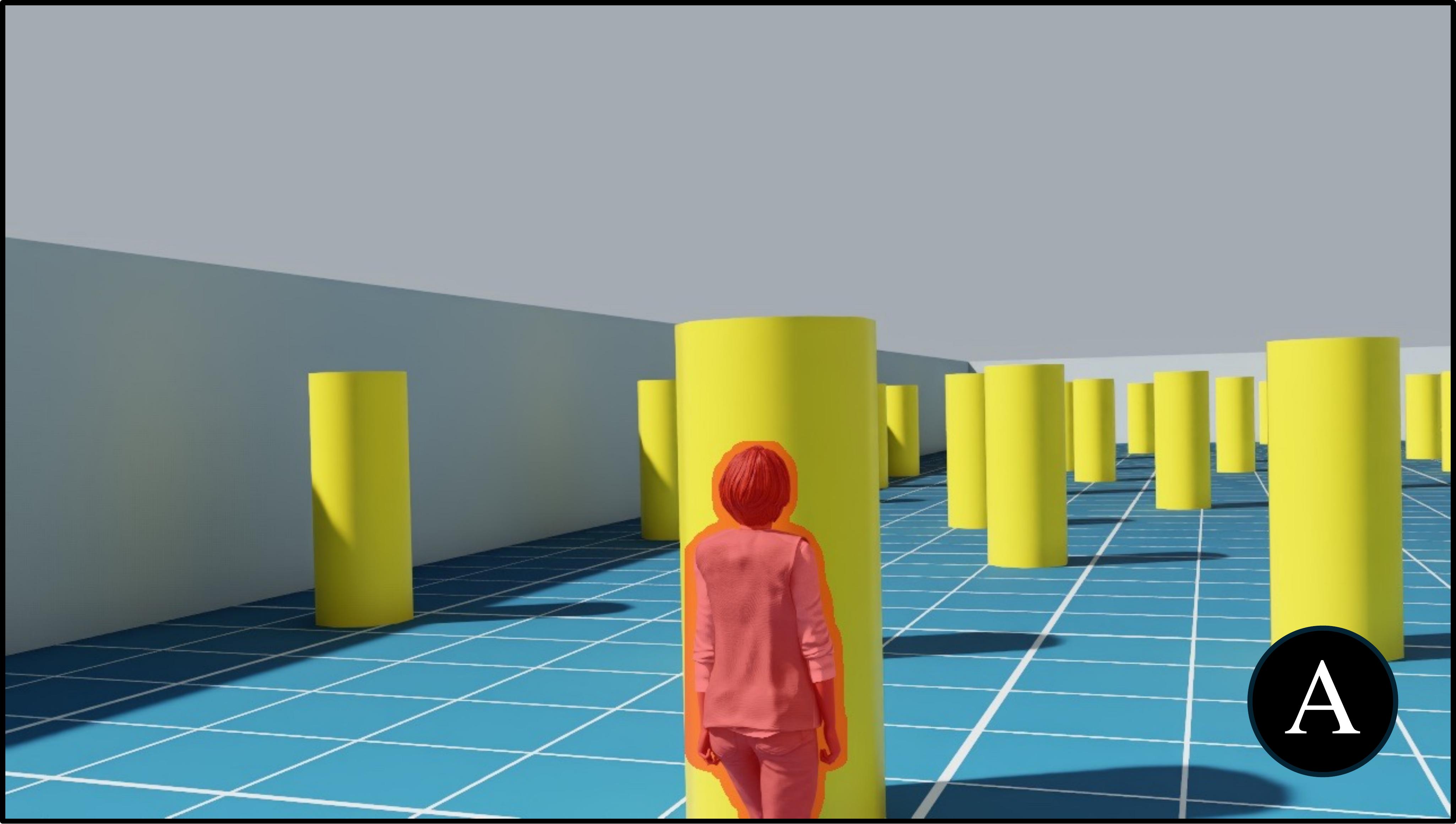}%
	}%
	\hfill
	\subfloat[Third-person perspective.]{%
		\includegraphics[width=0.238\textwidth]
		{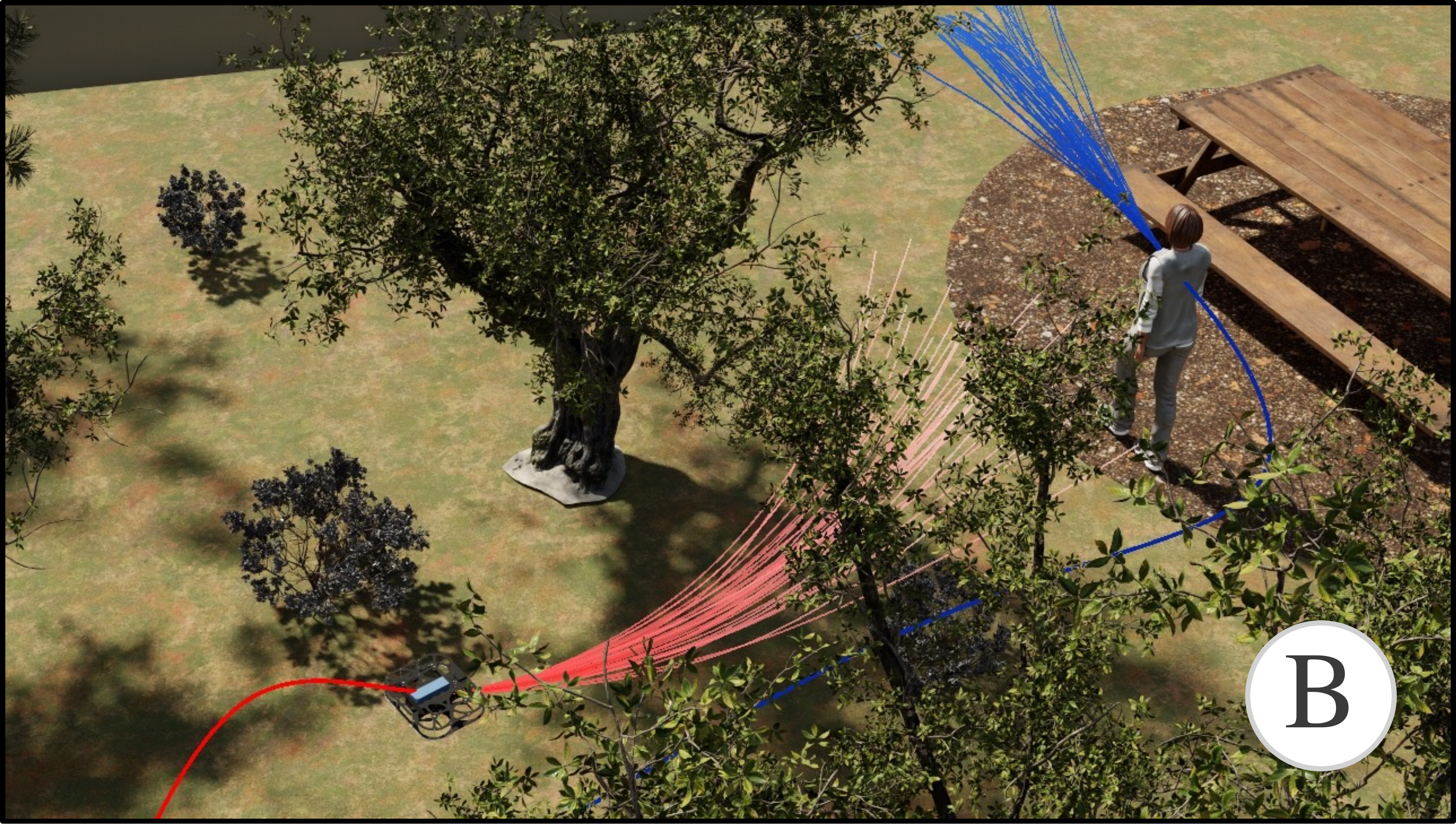}%
	}%
	\hfill
	\subfloat[Vehicle FPV perspective.]{%
		\includegraphics[width=0.238\textwidth]
		{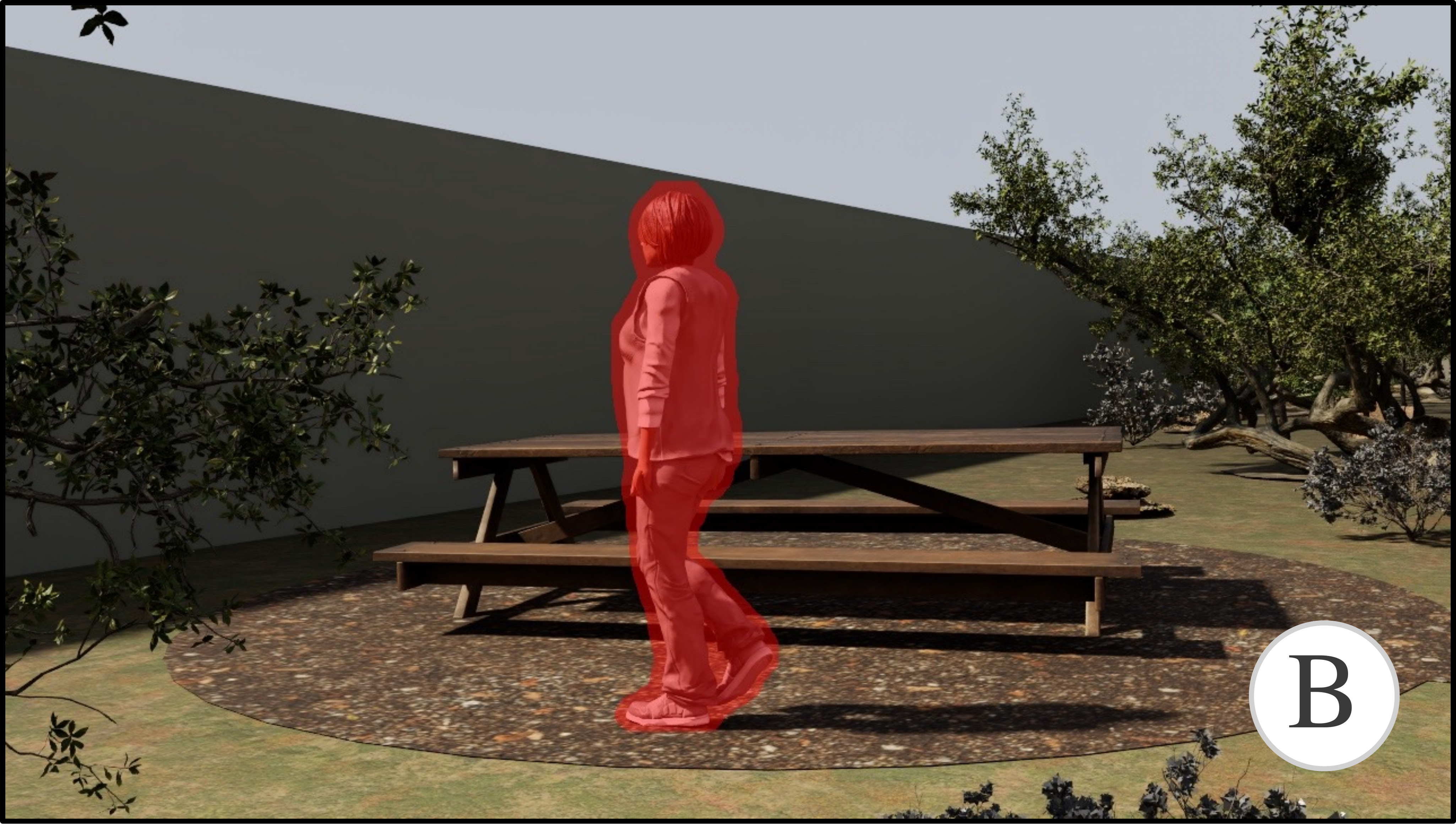}%
	}%
	\caption{3-D simulation environments adopted for performance evaluation. Top-down views (a) and (b) show the target (red) and vehicle (blue) trajectories, with white circles denoting their initial positions; third-person views (c) and (e) show the virtual target trajectories (blue) and MPPI rollouts (red); vehicle camera views (d) and (f) show the segmented target.}
	\label{fig:simulation_environments}
\end{figure*}

\subsection{Implementation Details}
\label{subsection:implementation_details}
Given the sampling-based nature of the PF-MPPI framework, particle propagation and trajectory rollouts must be performed in parallel, making real-time CPU execution infeasible for a large number of particles and rollouts. Consequently, the algorithm was implemented in Python using JAX \cite{jax2018github}, leveraging its just-in-time (JIT) compilation capabilities and CUDA backend to offload the computations to the GPU. Since JIT requires fixed-size vectors and matrices, we accommodate varying obstacle point cloud sizes by using a fixed-size buffer with an auxiliary mask identifying active points. A C++ voxel grid mapping framework is then queried at \SI{2}{\hertz} to retrieve map points within a \SI{15}{\meter} radius of the vehicle, downsampling when required to fit the buffer capacity. 

To mitigate the common issue of particle depletion and weight degeneracy in the PF, which can occur when prolonged predictions without measurement updates lead to state divergence, the lowest-weight particle is replaced before each update with a new sample initialized at the measured target position with the speed and heading of the highest-weight particle. These target position measurements are obtained using a YOLO26 nano model \cite{yolo26_ultralytics}, optimized with \textsc{NVIDIA\textsuperscript{\tiny\textregistered}} TensorRT FP16, to detect and segment human targets in the images provided by the vehicle's front-facing camera. The resulting segmentation mask is applied to the corresponding depth image to extract the relative target distance, which is then transformed into the inertial frame using the vehicle's estimated pose. Additionally, the mask is used to isolate the surrounding environment from the target in the depth data, producing in real time a target-free point cloud used by the aforementioned voxel grid mapping system.

The vehicle motion model introduced in Section \ref{subsection:discrete_multirotor_system_model} assumes that angular velocity and total thrust inputs are applied instantaneously. In practice, however, these are references tracked by an inner-loop controller with finite response dynamics. To approximately account for this response during the trajectory rollouts and mitigate high-frequency chattering in the control commands, we low-pass filter the sampled input sequences before propagating them through the multirotor model, thereby promoting temporal smoothness and introducing correlation between input perturbations across successive time steps \cite{colouredNoise,9835021}. 

\subsection{Simulation Environment}
\label{subsection:simulation_environment}
We evaluate the proposed framework using the high-fidelity 3-D simulator \textsc{NVIDIA\textsuperscript{\tiny\textregistered}} Isaac Sim and Pegasus Simulator \cite{10556959}. The PF-MPPI framework is integrated into a ROS 2 node, which communicates with the PX4 flight controller via a custom C++ interface. Simulations were performed on a desktop equipped with an \textsc{NVIDIA\textsuperscript{\tiny\textregistered}} RTX 3090 GPU and an AMD Ryzen 5900X CPU with \SI{64}{\giga\byte} of RAM.

Two distinct 3-D environments were developed, both with dimensions $\SI{65}{\meter} \times \SI{25}{\meter} \times \SI{3}{\meter}$, as illustrated in Fig.~\ref{fig:simulation_environments}. The first environment consists of $40$ -- $75$ randomly placed vertical cylinders, with a radius of \SI{0.4}{\meter} and height of \SI{2}{\meter}, to evaluate robustness to varying obstacle densities and layouts. The second features a static forest composed of realistic 3-D tree models, providing a more complex geometric challenge for obstacle avoidance and target occlusion. In both scenarios the target is represented by a simulated human agent moving between obstacles at speeds ranging from \SI{0.5}{\meter/\second} to \SI{3.0}{\meter/\second}. The simulated vehicle is a $5$-inch quadrotor equipped with a front-facing RGB-D camera providing $640 \times 480$ images at \SI{30}{\hertz}.

To ensure a fair evaluation of the tracking algorithm, target trajectories are generated to respect the vehicle's limited FOV and avoid scenarios where tracking would require the vehicle to move backward into unmapped regions, which would effectively require a \SI{360}{\degree} view of the environment. Trajectories are therefore mostly left-to-right in world coordinates with some variation, as shown in Fig. \ref{fig:simulation_environments}. The simulated target trajectories exclude maneuvres that would require the vehicle to fly backwards into unmapped regions, where obstacle collisions would stem from perception limits, i.e. absence of a rear-facing camera, rather than planning.

\begin{table}
	\centering
	\caption{Particle-filter and obstacle-representation parameters.}
	\label{tab:pf_modulation_parameters}
	\begingroup
	\footnotesize
	\setlength{\tabcolsep}{3pt}
	\renewcommand{\arraystretch}{1.1}
	
	\begin{tabular*}{\columnwidth}{
			@{\extracolsep{\fill}}lr lr@{}
		}
		\specialrule{1.5pt}{3pt}{3pt}
		\multicolumn{2}{c}{\textbf{Particle filter}} &
		\multicolumn{2}{c}{\textbf{Obstacle representation}} \\
		\cmidrule{1-2}\cmidrule{3-4}
		
		$\sigma_s$
		& $\SI{0.01}{\meter/\second}$
		& $R$ & $\SI{0.43}{\meter}$ \\
		
		$\sigma_{\min}$
		& $\SI{0.001}{\radian}$
		& $d_{\mathrm{obs}}$ & $\SI{1.20}{\meter}$ \\
		
		$\sigma_{\max}$
		& $\SI{3.0}{\radian}$
		& $\varepsilon_s$ & $0.02$ \\
		
		$s_0$
		& $\SI{0.03}{\meter/\second}$
		& $\delta$ & $0.001$ \\
		
		$\vect{R}_{\vect{z}}$
		& $0.01\vect{I}_3$
		&  \\
		\specialrule{1.5pt}{3pt}{0pt}
	\end{tabular*}
	\endgroup
\end{table}

\begin{table}
	\centering
	\caption{MPPI parameters and cost weights.}
	\label{tab:mppi_parameters}
	\begingroup
	\footnotesize
	\setlength{\tabcolsep}{3pt}
	\renewcommand{\arraystretch}{1.1}
	\begin{tabular*}{\columnwidth}{
			@{\extracolsep{\fill}}lr lr lr@{}
		}
		\specialrule{1.5pt}{3pt}{3pt}
		\multicolumn{2}{c}{\textbf{MPPI parameters}} &
		\multicolumn{4}{c}{\textbf{Cost weights}} \\
		\cmidrule{1-2}\cmidrule{3-6}
		$m$
		& $ \SI{1.5}{\kilogram}$
		& $\lambda_{xy}$ & $115.0$
		& $\lambda_{\mathrm{T}}$ & $0.1$ \\
		
		$\sigma_{\mathrm{T}}$
		& $\SI{0.8}{\newton}$
		& $\lambda_z$ & $110.0$
		& $\lambda_{\Delta\vectg{\omega}}$ & $15.0$ \\
		
		$\sigma_{\vectg{\omega}}$
		& $\SI{0.18}{\radian/\second}$
		& $\lambda_{\mathrm{h}}$ & $35.0$
		& $\lambda_{\vectg{\omega}_{xy}}$ & $30.0$ \\
		
		$d_{xy}^{\star}$
		& $\SI{3.0}{\meter}$
		& $\lambda_{\mathrm{v}}$ & $30.0$
		& $\lambda_{\vectg{\omega}_{z}}$ & $1.0$ \\
		
		$d_{\min}$
		& $\SI{1.5}{\meter}$
		& $\lambda_{\Delta\vect{R}}$ & $28.0$
		& $\lambda_{\mathrm{lim}}$ & $190.0$ \\
		
		$d_{\max}$
		& $\SI{8.0}{\meter}$
		& $\lambda_{\Delta\vect{v}}$ & $30.0$
		& $\lambda_{\mathrm{fov}}$ & $180.0$ \\
		
		$\varphi_h$
		& $\SI{30.0}{\degree}$
		& $\lambda_{\vect{v}}$ & $20.0$
		& $\lambda_{\mathrm{obs}}$ & $360.0$ \\
		
		$\varphi_v$
		& $\SI{22.5}{\degree}$
		& $\lambda_{\Delta\mathrm{T}}$ & $0.1$
		& $\lambda_{\mathrm{col}}$ & $500.0$ \\
		
		$\alpha$ & $0.01$ & & & $\lambda_{\mathrm{occ}}$& $200.0$\\
		$S$      & $2$    & & & $\lambda_{\mathrm{term}}$& $90.0$\\
        $\kappa$ & $0.01$ & & &                          &  \\
		\specialrule{1.5pt}{3pt}{0pt}
	\end{tabular*}
	\endgroup
\end{table}
The PF-MPPI configuration adopted for all experiments uses $N_p=300$ particles, $M=40$ virtual target trajectory hypotheses, selected from the $N_p$ particles, and $N=2,500$ rollouts per step with a horizon of $H=66$ steps. Control inputs are updated at approximately \SI{33}{\hertz} with $\Delta t = \SI{0.03}{\second}$, matching the update-rate of our inner-loop controller. The remaining parameters are summarized in Tables~\ref{tab:pf_modulation_parameters} and \ref{tab:mppi_parameters}. The framework requires, at runtime, approximately \SI{970}{\mega\byte} of GPU memory, with an additional \SI{540}{\mega\byte} for target segmentation, excluding the simulator and mapping framework. 

\vspace{-0.2cm}
\subsection{Comparison with State-of-the-Art Methods}
\label{subsection:comparison_with_other_methods}
The performance of the proposed framework is compared against two state-of-the-art methods: Elastic-Tracker \cite{elastric_tracker} and EVA-Tracker \cite{11696473}. To ensure a fair comparison, the original open-source implementations of these methods were migrated to ROS 2 and adapted for the Pegasus Simulator and our C++ PX4 interface, while preserving their original performance characteristics. Additionally, we also evaluate a variant of our method where the PF is replaced by a KF assuming a constant velocity target model. This serves as an ablation study to quantify the specific contribution of the proposed target localization and motion prediction approach.

\begin{figure}
	\centering
	\subfloat[Cylinders simulation environment.]{
		\centering
		\includegraphics[width=\linewidth]{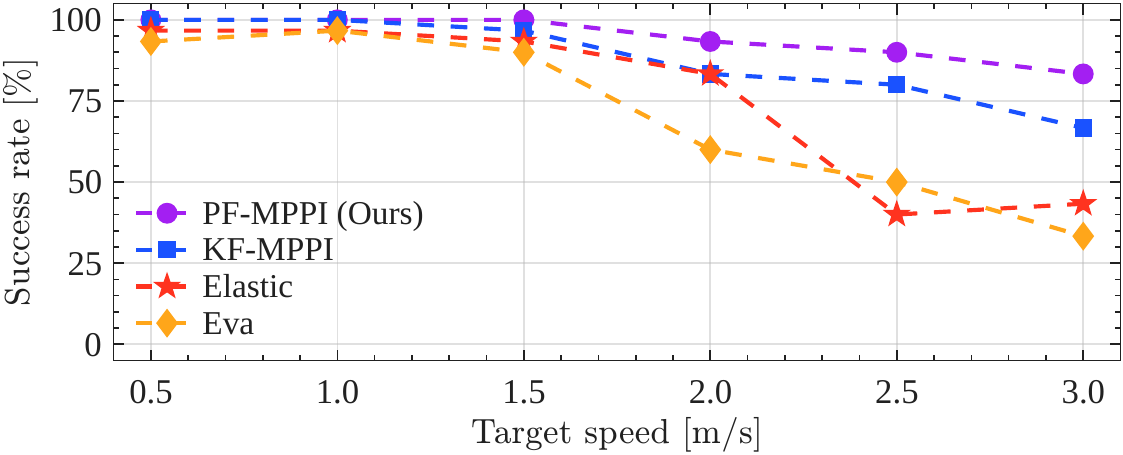}
		\label{subfig:monte_carlo_cylinders}
	}%
	\hfill
	\subfloat[Forest simulation environment.]{
		\centering
		\includegraphics[width=\linewidth]{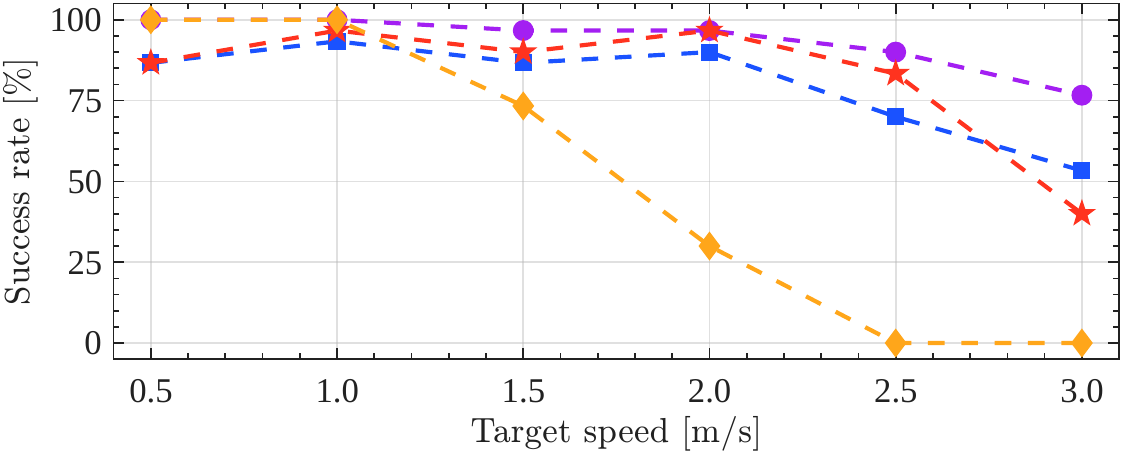}}%
	\caption{Benchmark results with success rate comparison with the baseline state-of-the-art works \cite{elastric_tracker,11696473} and an MPPI implementation with a constant model KF for different target velocities ($0.5$m/s to $3.0$m/s). Higher is better.}
	\label{fig:success_rates}
\end{figure}

Success rates as a function of target speed across the two simulation scenarios are presented in Fig.~\ref{fig:success_rates}. We conducted 30 independent Monte Carlo runs for each combination of environment, target speed and tracking method, yielding $1,440$ trials in total. This trial allocation balances the number of configurations tested with the number of independent runs per configuration. The estimated trajectory durations for successful runs range from \SI{40}{\second} to \SI{163}{\second}, with shorter durations corresponding to higher target speeds.

As shown in Fig.~\ref{fig:success_rates}, PF-MPPI achieves the highest success rate across all evaluated conditions. In the cylinders environment, PF-MPPI maintains a \SI{100}{\percent} success rate up to \SI{1.5}{\meter/\second} and a success rate of \SI{83.3}{\percent} at the highest target speed, significantly outperforming the MPPI with KF (\SI{66.7}{\percent}), Elastic (\SI{44.3}{\percent}), and EVA (\SI{33.3}{\percent}). In the forest environment, PF-MPPI maintains success rates of at least \SI{96.7}{\percent} up to \SI{2.0}{\meter/\second} and \SI{76.7}{\percent} at \SI{3.0}{\meter/\second}, exceeding the MPPI with KF and Elastic methods by \SI{23.3}{\percent} and \SI{36.7}{\percent}, respectively.

\begin{figure}
	\centering
	\subfloat[Cylinders simulation environment.]{
		\centering
		\includegraphics[width=\linewidth]{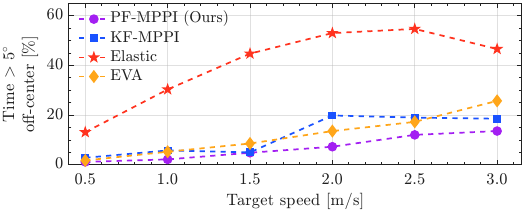}
		\label{subfig:horizontal_bearing_offset_5_deg_cylinders}
	}%
	\hfill
	\subfloat[Forest simulation environment.]{
		\centering
		\includegraphics[width=\linewidth]{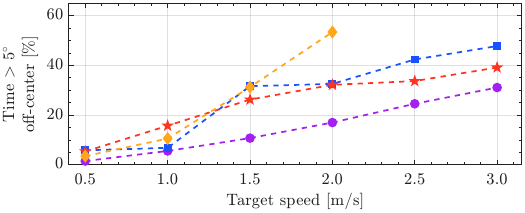}}%
	\caption{Horizontal target-centering mean percentage of the time during which the horizontal bearing exceeds a $5^\circ$ deviation from the image center. Lower is better.}
	\label{fig:horizontal_bearing_offset_5_deg}
\end{figure}

The MPPI with KF variant exhibits consistently lower success rates in both environments. Tracking failures typically occurred when the target was occluded by a cylinder or tree and subsequently underwent a rapid change in heading direction. In these instances, the single-hypothesis KF prediction diverges, causing the target to exit the camera FOV leading to an irrecoverable tracking failure. This highlights the advantage of considering multiple target trajectory hypotheses in the planning stage. Furthermore, EVA failed to complete any runs at speeds~$\geq \SI{2.5}{\meter/\second}$ in the forest environment. This failure is attributed to the gradient-based optimizer's inability to converge to a feasible solution within the fixed control loop time at such speeds in a very cluttered environment. In contrast, the sample-based nature of MPPI, despite not enforcing strict obstacle avoidance constraints in its optimization, allows for deterministic and fixed computation time per iteration to be ensured regardless of the cost landscape.

To evaluate the precision of target centering within the camera's FOV, we quantify the percentage of time the angle formed between the horizontal target bearing $\vect{b}_{\vect{h}}^{k}$ and the vehicle's $\vect{x}_{\mathrm{B}}^{k}$-axis, defined as 
\begin{equation*}
	\ell_{\mathrm{h}}^{k} = \arccos (\vect{x}_{\mathrm{B}}^{k\top}\vect{b}_{\vect{h}}^{k}),
\end{equation*} 
exceeds a threshold of $\theta_o = 5^{\circ}$. The off-centering percentage for each method is computed according to
\begin{equation}
	P_{\text{off}} = \frac{1}{L}\sum_{l=1}^{L} \frac{100}{K_l}\sum_{k=0}^{K_l-1}\mathbb{I}_{\{\ell_{\mathrm{h}}^{k} > \theta_o\}},
\end{equation}
where $K_l$ is the number of samples in trial $l$, $L$ is the total number of successful trials, and the indicator function denotes
\begin{equation}
	\mathbb{I}_{\{\ell_{\mathrm{h}}^{k} > \theta_o\}}
	=
	\begin{cases}
		1, & \text{ if } \ell_{\mathrm{h}}^{k} > \theta_o\\
		0, & \text{otherwise}
	\end{cases}.
\end{equation}
Fig.~\ref{fig:horizontal_bearing_offset_5_deg} demonstrates that PF-MPPI achieves the lowest mean off-centering percentage across all target speeds in both simulation environments. In the cylinders environment, $P_{\text{off}}$ for PF-MPPI increases from \SI{1.2}{\percent} at \SI{0.5}{\meter/\second} to \SI{13.6}{\percent} at \SI{3.0}{\meter/\second}, whereas the KF variant, EVA, and Elastic reach \SI{18.5}{\percent}, \SI{25.7}{\percent} and \SI{46.6}{\percent}, respectively. In the forest environment, the increase in off-centering is more pronounced due to higher obstacle density. However, PF-MPPI still outperforms the KF variant and Elastic with \SI{31.1}{\percent} compared to \SI{47.7}{\percent} and \SI{39.1}{\percent} at \SI{3.0}{\meter/\second}, respectively. EVA results are omitted for this environment due to its zero success rate. Vertical centering is excluded from this analysis as variations in the detected human body region shift the detector's vertical reference bearing, obscuring vertical-alignment errors with perception-induced variations.

\begin{figure*}
	\centering
	\subfloat[Cylinders simulation environment.]{
		\centering
		\includegraphics[width=\linewidth]{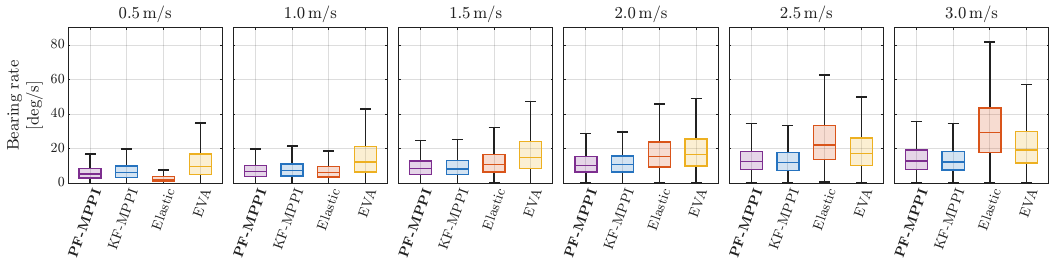}
		\label{subfig:target_distance_cylinders}
	}%
	\hfill
	\vspace{-0.2cm}
	\subfloat[Forest simulation environment.]{
		\centering
		\includegraphics[width=\linewidth]{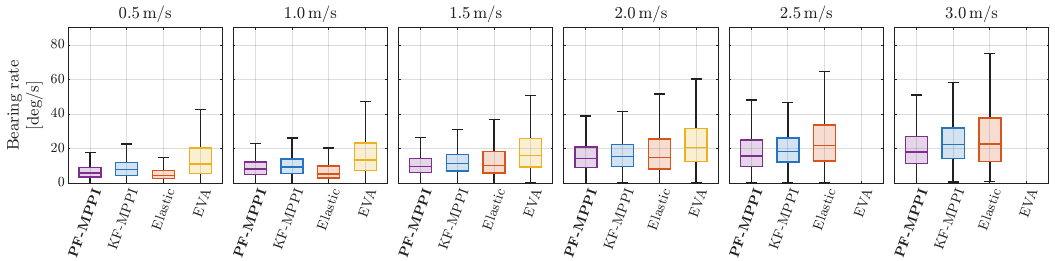}}%
	\caption{Bearing rate distributions across six target speeds (\SI{0.5}{\meter/\second} to \SI{3.0}{\meter/\second}) in the simulated cylinder and forest environments, respectively. Boxes show the bearing-rate distributions from successful trials. No EVA values are reported at \SI{2.5}{\meter/\second} and \SI{3.0}{\meter/\second} in the forest simulation environment as there were no successful trials.}
	\label{fig:target_distance_boxplots}
\end{figure*}
While the $P_{\text{off}}$ metric describes how closely the target remains aligned with the camera's forward direction, it does not capture how rapidly the target viewing direction changes. To assess this variation, we analyze the bearing rate $\omega_{\vect{b}_{\mathrm{B}}}^k$, defined as the angular displacement between consecutive unit-bearings expressed in the camera aligned body frame $\{\mathcal{B}\}$, according to
\begin{equation}
	\omega_{\vect{b}_{\mathrm{B}}}^k = \frac{
		\arccos\!\left(
		\vect{b}_{\mathrm{B}}^{k \top}
		\vect{b}_{\mathrm{B}}^{k+1}
		\right)
	}{\Delta t},
\end{equation}
where each bearing $\vect{b}_{\mathrm{B}}^k$ is obtained from a variation of \eqref{eqn:bearing_inertial_mn}, according to
\begin{equation}
	\vect{b}_{\mathrm{B}}^k = \vect{R}_{\mathrm{B}}^{k \top}\frac{\vect{p}_{\mathrm{T}}^{k} - \vect{p}_{\mathrm{B}}^{k}}{\|\vect{p}_{\mathrm{T}}^{k} - \vect{p}_{\mathrm{B}}^{k}\|} \in \mathbb{S}^2.
\end{equation}
This metric accounts for relative vehicle-target translation and vehicle rotation. Lower values indicate slower changes in the target direction within the camera frame and tend to be associated with higher visual stability.

Fig.~\ref{fig:target_distance_boxplots} presents bearing rate distributions obtained from successful trials, grouped by target speed and simulation environment. In the cylinders environment, PF-MPPI and its KF variant exhibit comparable bearing-rate distributions, particularly at higher target speeds. Elastic achieves lower bearing rates at low speeds, but its distributions shift toward higher values and become more dispersed as speed increases. EVA also generally exhibits higher bearing rates than PF-MPPI. In the forest environment, PF-MPPI maintains lower median bearing rates than the KF variant across all tested speeds and lower median values than Elastic at higher speeds.

To relate these visual characteristics to the vehicle's motion, we evaluate acceleration and jerk as measures of translational smoothness~\cite{flash1985coordination}. In particular, jerk also reflects changes in the total thrust variation and body angular rates~\cite{mellinger}, further motivating its analysis alongside the bearing rate.

\begin{table*}
	\centering
	\caption{Motion performance in the cylinders and forest simulation environments.}
	\label{tab:motion_combined}
	\begingroup
	\small
	\setlength{\tabcolsep}{3pt}
	\renewcommand{\arraystretch}{0.97}
	\begin{tabular*}{\textwidth}{@{\extracolsep{\fill}}clcccccc@{}}
		\specialrule{1.5pt}{0pt}{3pt}
		\textbf{Target speed} [m/s] & \multicolumn{1}{c}{\textbf{Method}} & \textbf{Success rate} $\uparrow$ & \textbf{Drone speed} & \textbf{Horizontal Distance} & \textbf{RMS accel.} $\downarrow$ & \textbf{RMS jerk} $\downarrow$ & \textbf{Smooth} $\downarrow$ \\
		& & [\%] & mean $\pm$ SD [m/s] & mean $\pm$ SD [m] & [m/s$^2$] & [m/s$^3$] & [m$^2$/s$^5$] \\
		\specialrule{1.5pt}{3pt}{3pt}
		\multicolumn{8}{c}{\textbf{(a) Cylinders simulation environment}} \\
		\midrule
		\multirow{4}{*}{0.5} & \textbf{PF-MPPI} & \textbf{100.0} & $0.53 \pm 0.21$ & $3.49 \pm 0.23$ & \textbf{0.33} & \textbf{0.54} & \textbf{38.26} \\
		& KF-MPPI & \textbf{100.0} & $0.55 \pm 0.21$ & $3.55 \pm 0.23$ & 0.35 & 0.59 & 48.43 \\
		& Elastic & 96.7 & $0.62 \pm 0.26$ & $3.11 \pm 0.28$ & 0.43 & 0.78 & 77.42 \\
		& EVA & 93.3 & $0.49 \pm 0.11$ & $3.16 \pm 0.08$ & 0.43 & 1.20 & 165.78 \\
		\midrule
		\multirow{4}{*}{1.0} & \textbf{PF-MPPI} & \textbf{100.0} & $1.05 \pm 0.34$ & $3.93 \pm 0.34$ & 0.69 & \textbf{1.03} & \textbf{61.74} \\
		& KF-MPPI & \textbf{100.0} & $1.08 \pm 0.30$ & $4.03 \pm 0.29$ & 0.69 & 1.05 & 63.23 \\
		& Elastic & 96.7 & $1.15 \pm 0.41$ & $3.38 \pm 0.44$ & 0.87 & 1.70 & 163.91 \\
		& EVA & 96.7 & $0.98 \pm 0.14$ & $3.38 \pm 0.13$ & \textbf{0.60} & 1.61 & 141.86 \\
		\midrule
		\multirow{4}{*}{1.5} & \textbf{PF-MPPI} & \textbf{100.0} & $1.55 \pm 0.46$ & $4.35 \pm 0.41$ & 1.06 & \textbf{1.68} & \textbf{104.59} \\
		& KF-MPPI & 96.7 & $1.56 \pm 0.29$ & $4.33 \pm 0.26$ & 0.98 & 1.76 & 113.08 \\
		& Elastic & 93.3 & $1.69 \pm 0.48$ & $3.71 \pm 0.44$ & 1.50 & 3.17 & 365.19 \\
		& EVA & 90.0 & $1.46 \pm 0.22$ & $3.66 \pm 0.20$ & \textbf{0.78} & 2.02 & 141.37 \\
		\midrule
		\multirow{4}{*}{2.0} & \textbf{PF-MPPI} & \textbf{93.3} & $2.04 \pm 0.52$ & $4.71 \pm 0.44$ & 1.31 & \textbf{2.07} & \textbf{115.36} \\
		& KF-MPPI & 83.3 & $2.12 \pm 0.48$ & $4.90 \pm 0.39$ & 1.37 & 2.24 & 128.43 \\
		& Elastic & 83.3 & $2.28 \pm 0.62$ & $3.43 \pm 0.48$ & 2.25 & 4.63 & 563.12 \\
		& EVA & 60.0 & $1.95 \pm 0.27$ & $4.00 \pm 0.32$ & \textbf{0.93} & 2.28 & 127.61 \\
		\midrule
		\multirow{4}{*}{2.5} & \textbf{PF-MPPI} & \textbf{90.0} & $2.49 \pm 0.61$ & $4.99 \pm 0.50$ & 1.51 & 2.50 & 141.74 \\
		& KF-MPPI & 80.0 & $2.58 \pm 0.44$ & $5.12 \pm 0.33$ & 1.60 & 2.93 & 161.05 \\
		& Elastic & 40.0 & $2.76 \pm 0.60$ & $3.93 \pm 0.44$ & 2.72 & 5.92 & 668.96 \\
		& EVA & 50.0 & $2.46 \pm 0.29$ & $4.35 \pm 0.41$ & \textbf{0.99} & \textbf{2.31} & \textbf{99.26} \\
		\midrule
		\multirow{4}{*}{3.0} & \textbf{PF-MPPI} & \textbf{83.3} & $2.91 \pm 0.54$ & $5.63 \pm 0.43$ & 1.53 & \textbf{2.52} & \textbf{108.98} \\
		& KF-MPPI & 66.7 & $3.05 \pm 0.43$ & $5.54 \pm 0.29$ & 1.79 & 3.33 & 157.92 \\
		& Elastic & 43.3 & $3.10 \pm 0.69$ & $4.61 \pm 0.38$ & 3.14 & 7.12 & 722.10 \\
		& EVA & 33.3 & $2.99 \pm 0.38$ & $4.84 \pm 0.63$ & \textbf{1.23} & 2.80 & 114.83 \\
		\specialrule{0.9pt}{4pt}{3pt}
		\multicolumn{8}{c}{\textbf{(b) Forest simulation environment}} \\
		\midrule
		\multirow{4}{*}{0.5} & \textbf{PF-MPPI} & \textbf{100.0} & $0.52 \pm 0.27$ & $3.69 \pm 0.43$ & \textbf{0.46} & \textbf{0.77} & \textbf{92.23} \\
		& KF-MPPI & 86.7 & $0.53 \pm 0.25$ & $3.69 \pm 0.41$ & 0.51 & 0.94 & 134.29 \\
		& Elastic & 86.7 & $0.60 \pm 0.30$ & $3.13 \pm 0.18$ & 0.76 & 1.85 & 529.64 \\
		& EVA & \textbf{100.0} & $0.47 \pm 0.25$ & $3.20 \pm 0.27$ & 0.86 & 2.33 & 856.13 \\
		\midrule
		\multirow{4}{*}{1.0} & \textbf{PF-MPPI} & \textbf{100.0} & $0.98 \pm 0.47$ & $4.02 \pm 0.60$ & 0.86 & \textbf{1.33} & \textbf{136.38} \\
		& KF-MPPI & 93.3 & $0.97 \pm 0.31$ & $4.08 \pm 0.40$ & \textbf{0.79} & 1.56 & 178.02 \\
		& Elastic & 96.7 & $1.04 \pm 0.37$ & $3.44 \pm 0.38$ & 0.84 & 1.65 & 201.81 \\
		& EVA & \textbf{100.0} & $0.88 \pm 0.30$ & $3.32 \pm 0.24$ & 0.99 & 2.62 & 521.74 \\
		\midrule
		\multirow{4}{*}{1.5} & \textbf{PF-MPPI} & \textbf{96.7} & $1.37 \pm 0.52$ & $4.29 \pm 0.57$ & \textbf{0.96} & \textbf{1.39} & \textbf{92.60} \\
		& KF-MPPI & 86.7 & $1.40 \pm 0.47$ & $4.52 \pm 0.54$ & 1.03 & 1.68 & 131.97 \\
		& Elastic & 90.0 & $1.52 \pm 0.40$ & $3.37 \pm 0.31$ & 1.46 & 3.22 & 487.70 \\
		& EVA & 73.3 & $1.31 \pm 0.38$ & $3.56 \pm 0.36$ & 1.17 & 2.92 & 403.15 \\
		\midrule
		\multirow{4}{*}{2.0} & \textbf{PF-MPPI} & \textbf{96.7} & $1.80 \pm 0.64$ & $4.53 \pm 0.65$ & \textbf{1.41} & \textbf{2.41} & \textbf{198.89} \\
		& KF-MPPI & 90.0 & $1.79 \pm 0.56$ & $4.69 \pm 0.55$ & 1.47 & 2.79 & 263.20 \\
		& Elastic & \textbf{96.7} & $1.87 \pm 0.60$ & $4.12 \pm 0.52$ & 1.87 & 3.86 & 511.01 \\
		& EVA & 30.0 & $1.71 \pm 0.58$ & $4.16 \pm 0.69$ & 1.50 & 3.59 & 442.82 \\
		\midrule
		\multirow{4}{*}{2.5} & \textbf{PF-MPPI} & \textbf{90.0} & $2.17 \pm 0.79$ & $4.73 \pm 0.82$ & 1.91 & \textbf{3.24} & \textbf{277.35} \\
		& KF-MPPI & 70.0 & $2.22 \pm 0.73$ & $5.00 \pm 0.64$ & \textbf{1.87} & 3.33 & 297.49 \\
		& Elastic & 83.3 & $2.20 \pm 0.62$ & $3.98 \pm 0.41$ & 2.24 & 5.09 & 679.41 \\
		& EVA & 0.0 & -- & -- & -- & -- & -- \\
		\midrule
		\multirow{4}{*}{3.0} & \textbf{PF-MPPI} & \textbf{76.7} & $2.54 \pm 0.77$ & $4.94 \pm 0.82$ & \textbf{2.11} & \textbf{3.62} & \textbf{276.21} \\
		& KF-MPPI & 53.3 & $2.55 \pm 0.75$ & $5.30 \pm 0.69$ & 2.19 & 3.95 & 325.47 \\
		& Elastic & 40.0 & $2.52 \pm 0.81$ & $4.80 \pm 0.78$ & 2.41 & 4.80 & 483.43 \\
		& EVA & 0.0 & -- & -- & -- & -- & -- \\
		\specialrule{1.5pt}{3pt}{0pt}
	\end{tabular*}
	\endgroup
	\par\vspace{3pt}
	\begin{minipage}{\textwidth}\footnotesize
		Motion metrics average of successful trials. Bold marks the highest success rate and lowest RMS acceleration, RMS jerk and integrated square jerk (smooth) within each simulation environment and target speed.
	\end{minipage}
\end{table*}

Acceleration and jerk values are obtained by locally fitting third-order polynomials to each vehicle velocity component over a 31~sample sliding window (\SI{1}{\second}) using Savitzky--Golay differentiation. Their first and second derivatives yield acceleration and jerk, respectively, with identical settings applied to all methods. Table~\ref{tab:motion_combined} shows the Root-mean-square (RMS) acceleration, jerk and integrated squared jerk (smooth), averaged equally across successful trials.

PF-MPPI achieves the lowest RMS jerk and integrated squared jerk in five out of six target speeds in the cylinders environment and at every target speed in the forest environment. At \SI{3.0}{\meter/\second} in cylinders, for example, its RMS jerk is \SI{2.52}{\meter/\second^3}, compared with \SI{3.33}{\meter/\second^3} for the KF variant and \SI{7.12}{\meter/\second^3} for Elastic. However, EVA achieves a lower RMS acceleration at almost every cylinder speed and lower jerk at \SI{2.5}{\meter/\second}. 

The horizontal distance results also illustrate the flexibility of the proposed tracking objective. The desired horizontal distance $d_{xy}^{\star} = \SI{3.0}{\meter}$ is treated as one of several objectives, allowing the vehicle to adjust its distance while balancing between multiple tracking, smoothness, vision and obstacle-avoidance requirements. The mean horizontal separation generally increases with target speed, reaching \SI{5.63}{\meter} in cylinders and \SI{4.94}{\meter} in the forest environment at \SI{3.0}{\meter/\second}.

Together, these results demonstrate that PF-MPPI combines high tracking success with comparatively low bearing rates and consistently low vehicle jerk, while maintaining some variation in the tracking distance. The observed motion results are consistent with the objectives proposed in the cost function.
\section{Experimental Results}
\label{sec:experiments}
In this section, we present the experimental setup used to validate the PF-MPPI framework, followed by a series of indoor flight experiments evaluating its performance and onboard execution. 

\subsection{Experimental Setup} 
\label{subsec:experimental_setup}
We validate the PF-MPPI framework in a closed indoor environment (\SI{5}{\meter} $\times$ \SI{8}{\meter} $\times$ \SI{2.5}{\meter}) equipped with an OptiTrack MOCAP system for ground-truth data acquisition. The quadrotor platform has a mass of approximately \SI{1.5}{\kilogram} and a thrust-to-weight ratio of $2.6$. The vehicle is equipped with an \textsc{NVIDIA\textsuperscript{\tiny\textregistered}} Jetson Orin Nano onboard computer with \SI{8}{\giga\byte} of shared memory running ROS 2 Humble, an RGB camera aligned with the vehicle's $\vect{x}_{\mathrm{B}}$-axis capturing $640 \times 480$ images at \SI{30}{\hertz}, and a Kakute H7 microcontroller running PX4. 

The distance to the target is computed from MOCAP data and corrupted with Gaussian noise to simulate realistic sensor uncertainty. This distance measurement complements the bearing measurement obtained from the onboard target segmentation module. The environment point cloud map is acquired prior to the flight experiments and loaded via the auxiliar C++ voxel grid mapping framework described in Section \ref{subsection:implementation_details}.
 
The number of particles, virtual target trajectory hypotheses, rollouts and prediction horizon are consistent with those adopted in Section~\ref{sec:simulation_results}. To account for the computational constraints of the onboard GPU, the PF-MPPI framework is executed at \SI{11}{\hertz}. Each optimization iteration computes a sequence of control inputs with discrete time-interval of $\Delta t = $ \SI{0.03}{\second}. To maintain synchronization with the inner-loop control rate, three control input steps are executed per optimization iteration, instead of one. The execution time for each algorithm component is summarized in Table~\ref{tab:computation_time}.
\begin{table}
	\centering
	\caption{Computation Time of Each System Component}
	\label{tab:computation_time}
	\begin{tabular}{@{}lcc@{}}
		\specialrule{1.5pt}{0pt}{3pt}
		\textbf{System component} &
		\textbf{GeForce RTX 3090} &
		\textbf{Jetson Orin Nano} \\
		\specialrule{1.5pt}{0pt}{3pt}
		Target segmentation         & \SI{2.08}{\milli\second} & \SI{9.09}{\milli\second} \\
		Particle filter step        & \SI{2.34}{\milli\second} & \SI{7.70}{\milli\second} \\
		Virtual target trajectory rollouts & \SI{3.50}{\milli\second} & \SI{8.79}{\milli\second} \\
		MPPI rollouts                & \SI{17.12}{\milli\second} & \SI{47.37}{\milli\second} \\
		\midrule
		Total                       & \SI{25.04}{\milli\second} & \SI{72.95}{\milli\second} \\
		\specialrule{1.5pt}{0pt}{3pt}
	\end{tabular}
\end{table}

Experiments are divided into two scenarios featuring four and five vertical pillar obstacles, respectively. Each obstacle measures approximately (\SI{0.32}{\meter} $\times$ \SI{0.37}{\meter}) with heights ranging from \SI{1.7}{\meter} to \SI{2.0}{\meter}, allowing for the evaluation of the algorithm under varying obstacle densities. The desired horizontal following distance is set to $d_{xy}^{\star} = \SI{1.5}{\meter}$, with soft-constraint limits of $d_{\min} = \SI{0.5}{\meter}$ and $d_{\max} = \SI{3.5}{\meter}$.

\vspace{-0.1cm}
\subsection{Experiment with Four Obstacles}
\label{subsection:experiment_with_4_obstacles}
\begin{figure*}
	\centering
	\begin{minipage}[t]{0.492\textwidth}
		\vspace{0pt}
		\centering
		\subfloat[Experimental arena and executed trajectories.\label{fig:photo_experiment_with_4_obstacles}]{%
			\includegraphics[width=\textwidth]
			{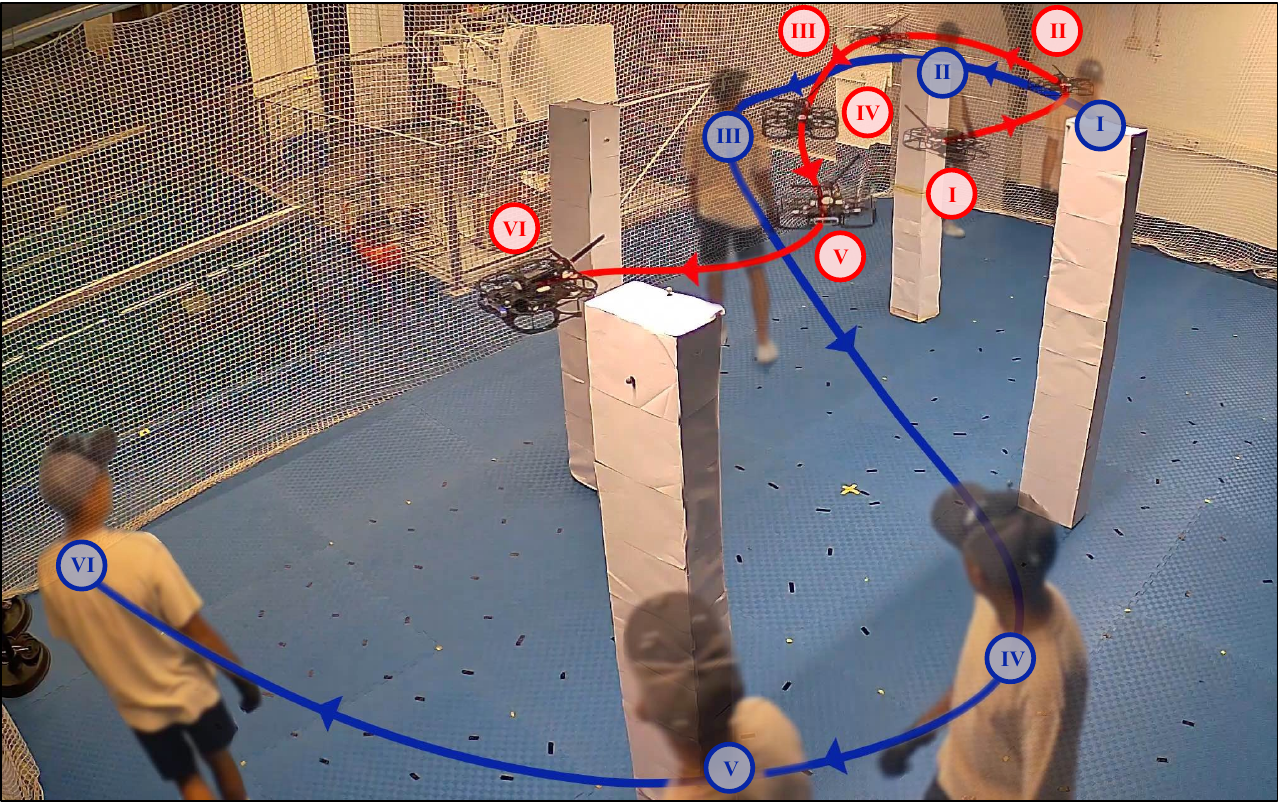}%
		}
	\end{minipage}%
	\hfill
	\begin{minipage}[t]{0.492\textwidth}
		\vspace{0pt}
		\centering
		\subfloat[2-D map view with synchronized vehicle and target snapshots.\label{fig:map_experiment_with_4_obstacles}]{%
			\includegraphics[width=\textwidth]
			{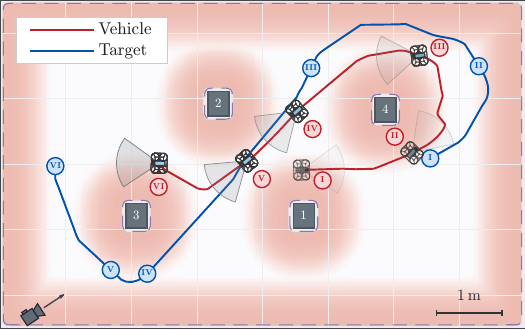}%
		}
	\end{minipage}
	\par
	\subfloat[$t_1=\SI{3.3}{\second}$]{%
		\includegraphics[width=0.155\textwidth]
		{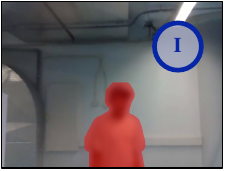}%
	}%
	\hfill
	\subfloat[$t_2=\SI{6.3}{\second}$]{%
		\includegraphics[width=0.155\textwidth]
		{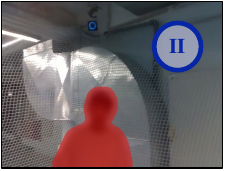}%
	}%
	\hfill
	\subfloat[$t_3=\SI{12.0}{\second}$]{%
		\includegraphics[width=0.155\textwidth]
		{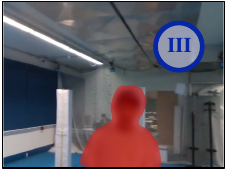}%
	}%
	\hfill
	\subfloat[$t_4=\SI{15.1}{\second}$]{%
		\includegraphics[width=0.155\textwidth]
		{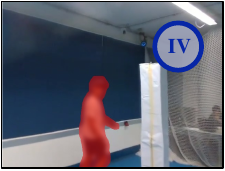}%
	}%
	\hfill
	\subfloat[$t_5=\SI{16.2}{\second}$]{%
		\includegraphics[width=0.155\textwidth]
		{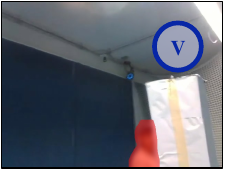}%
	}%
	\hfill
	\subfloat[$t_6=\SI{18.1}{\second}$]{%
		\includegraphics[width=0.155\textwidth]
		{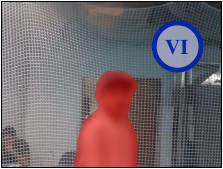}%
	}%
	\caption{Representative indoor flight experiment segment in a MOCAP equipped arena with four vertical obstacles near four walls, where the quadrotor follows a human target. Red and blue trajectories show the quadrotor and target trajectories, respectively. The bottom images show the quadrotor camera output at six selected time instants.}
	\label{fig:experiment_with_4_obstacles}
\end{figure*}

\begin{figure}
	\centering
	\subfloat[Horizontal target-vehicle distance.]{
		\centering
		\includegraphics[width=0.99\linewidth]{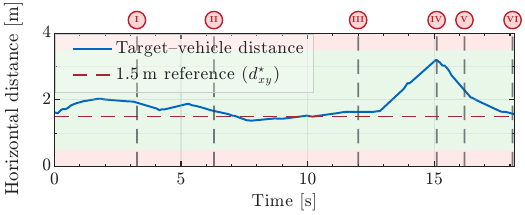}
	}%
	\hfill
	\subfloat[Vehicle and target speeds.]{
		\centering
		\includegraphics[width=0.99\linewidth]{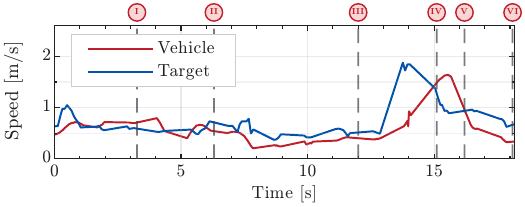}
	}%
	\caption{Target-vehicle distance and speed during the real experiment with four column obstacles. The dashed horizontal line marks the \SI{1.5}{\meter} reference, and the green band spans from \SI{0.5}{\meter} -- \SI{3.5}{\meter} and corresponds to the distance soft-constraint limits. The dashed vertical lines mark the time snapshots.}
	\label{fig:real_experiment_4_obstacles_target_distance}
\end{figure}

\begin{figure}
	\centering
	\subfloat[Horizontal target misalignment relative to the camera optical axis.]{
		\centering
		\includegraphics[width=0.99\linewidth]{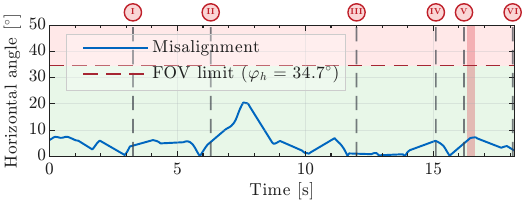}
	}%
	\hfill
	\subfloat[Vertical target misalignment relative to the camera optical axis.]{
		\centering
		\includegraphics[width=0.99\linewidth]{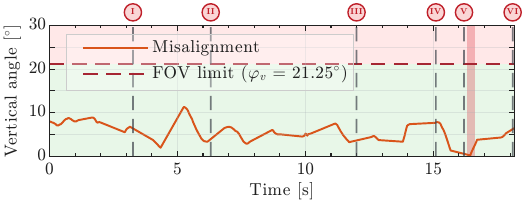}
	}%
	\caption{Horizontal and vertical target-vehicle alignment. The green band denote the horizontal and vertical FOV limits, respectively. The vertical red strip at $t\in[16.3,16.6]\,\mathrm{s}$ corresponds to a brief target occlusion period. The dashed vertical lines mark the time snapshots.}
	\label{fig:real_experiment_4_obstacles_fov_alignment}
\end{figure}

In the first scenario, the quadrotor follows a person moving among four vertical obstacles. Fig.~\ref{fig:experiment_with_4_obstacles} (a) illustrates a representative segment of this experiment, providing a top-down view of the trajectories with six vehicle and target snapshots, labeled \circledroman{I} -- \circledroman{VI}. Fig.~\ref{fig:experiment_with_4_obstacles} (b) provides a planar map of the environment, where the smooth obstacle field is represented by a pink gradient, and a camera symbol denotes the position and perspective from which the top-view image was acquired. Corresponding onboard camera images with the segmented target are shown in Fig.~\ref{fig:experiment_with_4_obstacles} (c) -- (h) with their respective timestamps. The target--vehicle horizontal distance and speed are shown in Fig.~\ref{fig:real_experiment_4_obstacles_target_distance}, where green region denotes the distance limited by the soft-constraints and the red dashed line the desired tracking distance. Target tracking effectiveness is analyzed in Fig.~\ref{fig:real_experiment_4_obstacles_fov_alignment}, which plots the horizontal and vertical angles between the bearing vector and the vehicle's $\vect{x}_{\mathrm{B}}$-axis. The green region denotes angles within the~ camera's FOV, while the red vertical section indicates a period of target occlusion.

In intervals \circledroman{I} -- \circledroman{III}, the vehicle successfully follows the target from behind while contouring obstacle 4 near the net wall, as shown in Fig.~\ref{fig:experiment_with_4_obstacles}. During this phase, the vehicle maintains the target at a relative distance of approximately \SI{1.5}{\meter}, consistent with $d_{xy}^{\star}$, while the target moves at approximately \SI{0.5}{\meter/\second} (see Fig.~\ref{fig:real_experiment_4_obstacles_target_distance}). In between \circledroman{II} and \circledroman{III} there is a slight horizontal angle offset peak of approximately \SI{20}{\degree} which corresponds to the target moving around the obstacle forcing the vehicle to contour the obstacle in order to not collide, while quickly rotating about its $\vect{z}_{\mathrm{B}}$-axis, after which this value stabilizes below \SI{10}{\degree}.

Between instants \circledroman{III} and \circledroman{IV}, the target performs a short sprint in the open space between obstacles 1 and 2, reaching a peak speed of approximately \SI{1.9}{\meter / \second} and causing the relative distance to increase to \SI{3.1}{\meter}. The vehicle responds by increasing its speed to \SI{1.7}{\meter / \second} to close the gap and recover the desired following distance. Subsequently, during the interval \circledroman{V} -- \circledroman{VI}, a brief occlusion occurs as the target passes behind pillar 3 (see Fig.~\ref{fig:real_experiment_4_obstacles_fov_alignment}). The vehicle successfully predicts the target's trajectory continuity, maintaining a stable pursuit despite the temporary loss of the target visual detection.

A key behavior observed in this scenario is that the vehicle does not strictly mirror the target's trajectory. Instead, it identified an alternative trajectory that intercepted the target after it passed by obstacle 3. This behavior emerges naturally from the combination of the multiple hypotheses target motion prediction strategy with the multi-objective cost function.

To analyze the average motion performance, the experiment was repeated for five flights with durations ranging from \SI{50}{\second} -- \SI{74}{\second} where the target moves in between the obstacles performing different trajectories. In Table \ref{tab:real_motion_four_obstacles} it is shown that the average horizontal distance remains close to \SI{1.6}{\meter} with a standard deviation of \SI{4}{\centi\meter}. Furthermore, the RMS acceleration, RMS jerk, and smoothness values are consistent with the simulation results obtained for targets moving at \SI{0.5}{\meter/\second} -- \SI{1.0}{\meter/\second} in the cylinders environment.
\begin{table}
	\centering
	\footnotesize
	\setlength{\tabcolsep}{3pt}
	\caption{Experiments with 4 obstacles. 5 flights with \SI{50}{\second} -- \SI{74}{\second}}
	\label{tab:real_motion_four_obstacles}
	\begin{tabular*}{\columnwidth}{@{\extracolsep{\fill}}cccc@{}}
		\specialrule{1.5pt}{0pt}{3pt}
		\textbf{Horizontal Distance} & \textbf{RMS accel.} $\downarrow$ & \textbf{RMS jerk} $\downarrow$ & \textbf{Smooth} $\downarrow$ \\
		{}[m] & [m/s$^2$] & [m/s$^3$] & [m$^2$/s$^5$] \\
		\specialrule{1.5pt}{3pt}{3pt}
		$1.624 \pm 0.043$ & 0.412 & 0.854 & 39.153 \\
		\specialrule{1.5pt}{3pt}{0pt}
	\end{tabular*}
\end{table}

\vspace{1em}
\subsection{Experiment with Five Obstacles}
\label{subsection:experiment_with_5_obstacles}
\begin{figure*}
	\centering
	\begin{minipage}[t]{0.492\textwidth}
		\vspace{0pt}
		\centering
		\subfloat[Experimental arena and executed trajectories.\label{fig:experiment_photo}]{%
			\includegraphics[width=\textwidth]
			{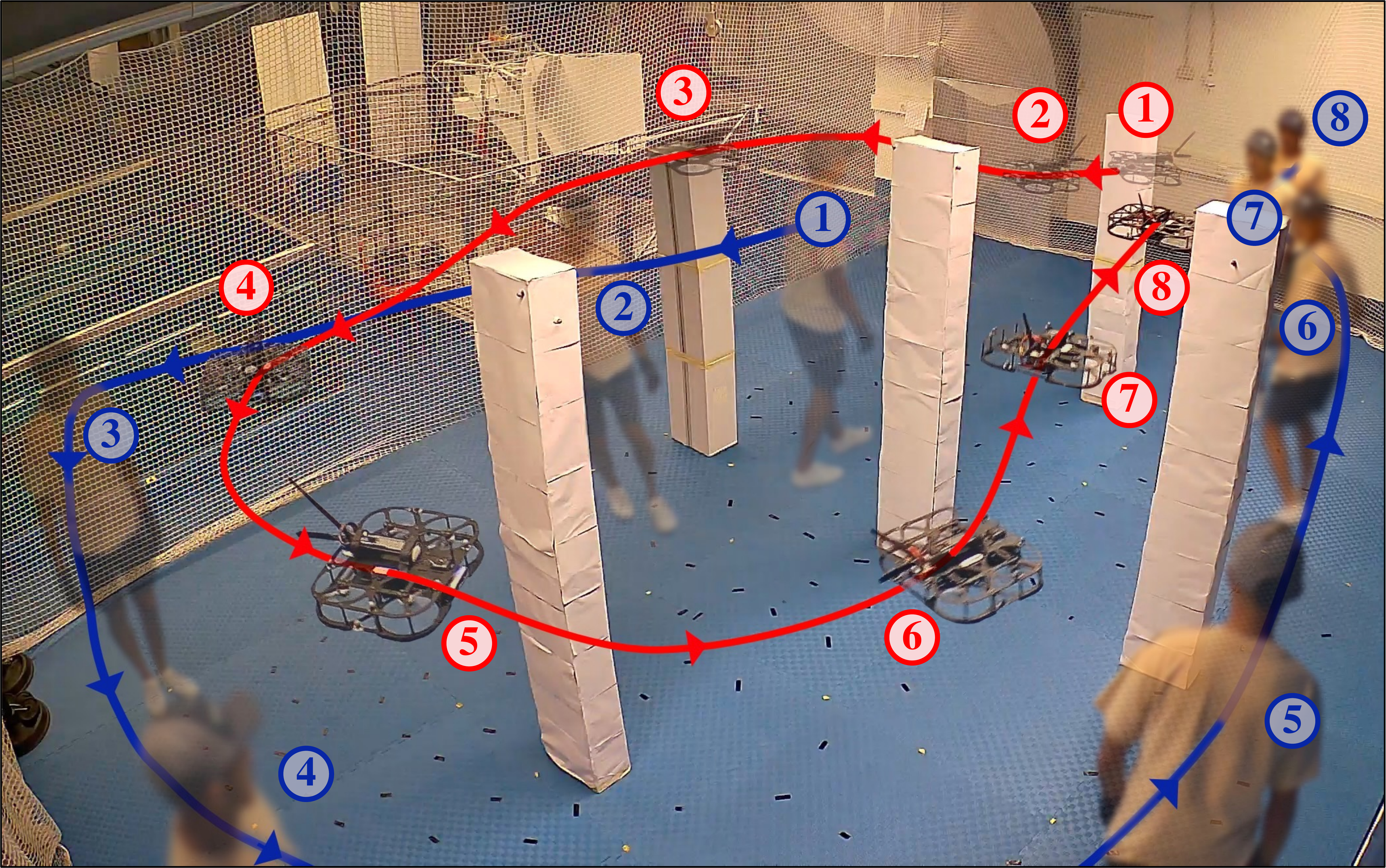}%
		}
	\end{minipage}%
	\hfill
	\begin{minipage}[t]{0.492\textwidth}
		\vspace{0pt}
		\centering
		\subfloat[2-D map view with synchronized vehicle and target snapshots.\label{fig:experiment_map_5_obstacles}]{%
			\includegraphics[width=\textwidth]
			{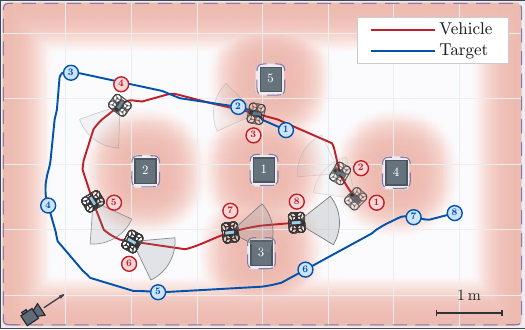}%
		}
	\end{minipage}
	\par
	\subfloat[$t_1=\SI{9.3}{\second}$]{%
		\includegraphics[width=0.155\textwidth]
		{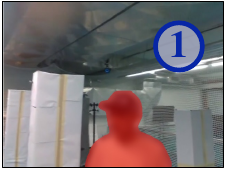}%
	}%
	\hfill
	\subfloat[$t_2=\SI{11.1}{\second}$]{%
		\includegraphics[width=0.155\textwidth]
		{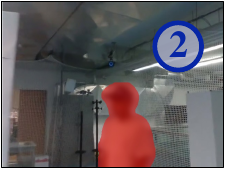}%
	}%
	\hfill
	\subfloat[$t_3=\SI{13.2}{\second}$]{%
		\includegraphics[width=0.155\textwidth]
		{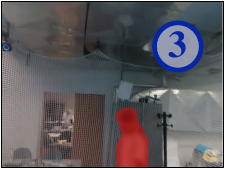}%
	}%
	\hfill
	\subfloat[$t_4=\SI{16.8}{\second}$]{%
		\includegraphics[width=0.155\textwidth]
		{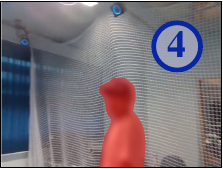}%
	}%
	\hfill
	\subfloat[$t_6=\SI{21.6}{\second}$]{%
		\includegraphics[width=0.155\textwidth]
		{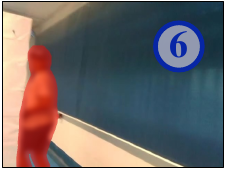}%
	}%
	\hfill
	\subfloat[$t_8=\SI{24.2}{\second}$]{%
		\includegraphics[width=0.155\textwidth]
		{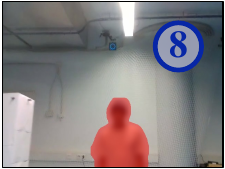}%
	}%
	\caption{Representative indoor flight experiment segment in a MOCAP-equipped arena with five vertical obstacles near four walls, where the quadrotor follows a human target. Red and blue trajectories show the quadrotor and target trajectories, respectively. The bottom images show the quadrotor camera output at six selected time instants.}
	\label{fig:experiment}
\end{figure*}

\begin{figure}
	\centering
	\subfloat[Horizontal target-vehicle distance.]{
		\centering
		\includegraphics[width=0.99\linewidth]{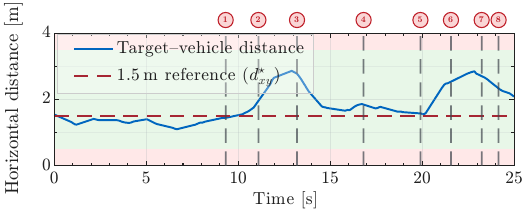}
	}%
	\hfill
	\subfloat[Vehicle and target speeds.]{
		\centering
		\includegraphics[width=0.99\linewidth]{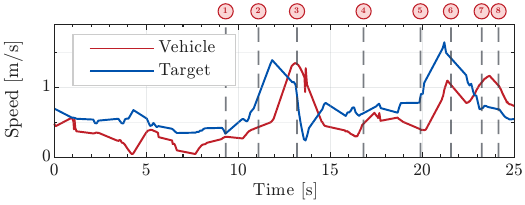}
	}%
	\caption{Target-vehicle distance and speed during the real experiment with five column obstacles. The dashed horizontal line marks the \SI{1.5}{\meter} reference, and the green band spans from \SI{0.5}{\meter} -- \SI{3.5}{\meter} and corresponds to the distance soft-constraint limits. The dashed vertical lines mark the time snapshots.}
	\label{fig:real_experiment_5_obstacles_target_distance}
\end{figure}

In the second experiment, obstacle density is increased using a new configuration with five obstacles, as shown in Fig.~\ref{fig:experiment}. Analogously to the previous scenario, the 2-D map in  Fig.~\ref{fig:experiment} (b) highlights regions of high obstacle density, specifically where the fields of obstacles 1, 3, and 5 overlap with the surrounding walls. In this trial, the target moves from \circledroman{1} to \circledroman{2} at an average speed of \SI{0.5}{\meter/\second}, with the vehicle maintaining a horizontal distance close to $d_{xy}^{\star} = \SI{1.5}{\meter}$ (see Fig.~\ref{fig:real_experiment_5_obstacles_target_distance}).

\begin{figure}
	\centering
	\includegraphics[width=0.99\linewidth]{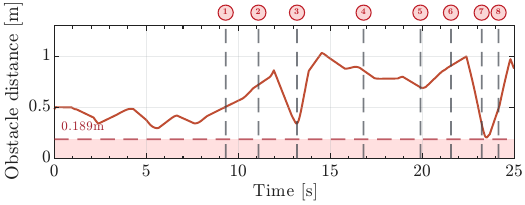}
	\vspace{-0.65cm}
	\caption{Vehicle distance to the nearest point in the obstacle point cloud.}
	\label{fig:vehicle_obstacle_distance}
\end{figure}

Between instants \circledroman{2} and \circledroman{3}, the target accelerates between obstacles 1 and 5, reaching a maximum speed of \SI{1.4}{\meter/\second} and a peak horizontal separation of \SI{2.9}{\meter}. The vehicle responds by increasing its velocity as the target approaches the maximum distance soft-limit, passing closely by obstacle 5 (as shown in Fig.~\ref{fig:vehicle_obstacle_distance}) to close the gap, before decelerating as the target returns to a walking pace of approximately \SI{0.5}{\meter/\second}.
\vfill\null

\begin{figure}
	\centering
	\subfloat[Horizontal target misalignment relative to the camera optical axis.]{
		\centering
		\includegraphics[width=.99\linewidth]{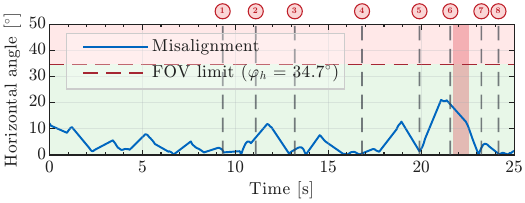}
	}%
	\hfill
	\subfloat[Vertical target misalignment relative to the camera optical axis.]{
		\centering
		\includegraphics[width=0.99\linewidth]{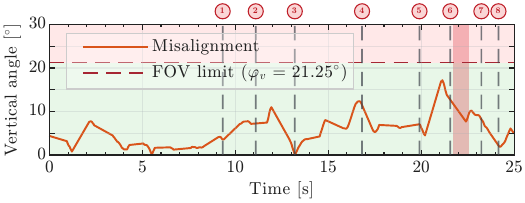}
	}%
	\caption{Horizontal and vertical target-vehicle alignment. The green band denote the horizontal and vertical FOV limits, respectively. The vertical red strip at $t\in[21.70,22.57]\,\mathrm{s}$ corresponds to a brief target occlusion period. The dashed vertical lines mark the time snapshots.}
	\label{fig:real_experiment_5_obstacles_fov_alignment}
\end{figure}

From \circledroman{4} to \circledroman{5}, the target navigates around obstacle 2 near the walls and subsequently performs another small sprint, reaching \SI{1.6}{\meter/\second} while passing between obstacle 3 and the wall. Between \circledroman{5} and \circledroman{7}, the vehicle attempts to close the 
gap, but its speed only achieves a maximum of \SI{1}{\meter/\second} due to the high obstacle density in the region. Consequently, the horizontal and vertical alignment errors increase to \SI{21}{\degree} and \SI{17}{\degree}, respectively (see Fig.~\ref{fig:real_experiment_5_obstacles_fov_alignment}). Additionally, near \circledroman{6}, a brief occlusion occurs as the target passes behind obstacle 3. The vehicle chooses a trajectory that passes between obstacles 1 and 3, again demonstrating an intercepting behavior and the flexibility in the executed trajectories, rather than just mirroring the target trajectories.
As a result, at \circledroman{7}, the vehicle reduces its distance to the nearest obstacle to the minimum allowable limit while passing pillar 3 to restore target visibility. Toward the end of the trial, at \circledroman{8}, the target speed decreases, allowing the vehicle to restore the desired horizontal distance and align itself with the target.

Table \ref{tab:real_motion_five_obstacles} summarizes the average performance over five independent trials with durations between \SI{59}{\second} -- \SI{90}{\second}. The average horizontal distance was slightly lower at \SI{1.56}{\meter} with a standard deviation of \SI{3.4}{\centi\meter}, and the acceleration, jerk, and smoothness metrics remained consistent with the results from the four-obstacle scenario.
\begin{table}[H]
	\centering
	\footnotesize
	\setlength{\tabcolsep}{3pt}
	\caption{Experiments with 5 obstacles. 5 flights with \SI{59}{\second} -- \SI{90}{\second}}
	\label{tab:real_motion_five_obstacles}
	\begin{tabular*}{\columnwidth}{@{\extracolsep{\fill}}cccc@{}}
		\specialrule{1.5pt}{0pt}{3pt}
		\textbf{Horizontal Distance} & \textbf{RMS accel.} $\downarrow$ & \textbf{RMS jerk} $\downarrow$ & \textbf{Smooth} $\downarrow$ \\
		{}[m] & [m/s$^2$] & [m/s$^3$] & [m$^2$/s$^5$] \\
		\specialrule{1.5pt}{3pt}{3pt}
		$1.561 \pm 0.034$ & 0.369 & 0.790 & 39.331 \\
		\specialrule{1.5pt}{3pt}{0pt}
	\end{tabular*}
\end{table}
\section{Conclusion}
\label{sec:conclusion}
This work has presented a novel PF-MPPI framework for autonomous aerial target tracking using a multirotor vehicle. The proposed PF formulation combines the speed-dependent direction uncertainty with a modulation matrix strategy for obstacle-aware particle propagation, producing a distribution of physically feasible target-motion predictions. These predictions are integrated into an MPPI controller, enabling the candidate vehicle rollouts to be evaluated against multiple weighted target-trajectory hypotheses. The resulting formulation jointly optimizes for target tracking, obstacle avoidance, target visibility, and motion smoothness objectives. High-fidelity 3-D simulations carried out using \textsc{NVIDIA\textsuperscript{\tiny\textregistered}} Isaac Sim and Pegasus Simulator showcase the performance of the proposed algorithm, and compare it with state-of-the-art baselines. Real-world indoor flight experiments in a MOCAP arena using a quadrotor equipped with an \textsc{NVIDIA\textsuperscript{\tiny\textregistered}} Jetson Orin Nano have demonstrated that the complete pipeline can operate fully onboard. Future work will involve validating the system in large-scale outdoor environments, extending the framework to multi-target scenarios, and accounting for dynamic obstacles in the environment.

\section*{Acknowledgments}
\label{sec:acknowledgements}
The authors gratefully acknowledge Manuel Rufino and Luís Sebastião for their assistance during the experimental setup, and Gil Serrano, Pedro Santos, António Nunes, André Fonte and Miguel Araújo for the discussions that helped improve the quality of this work.

\bibliographystyle{IEEEtran}
\bibliography{bibliography}

\end{document}